\documentclass[10pt]{article}
\PassOptionsToPackage{table}{xcolor}
\usepackage{amsmath,amssymb,amsthm,bm,graphicx,booktabs,array,tabularx,tikz,placeins,enumitem,xurl,fontawesome5}
\usetikzlibrary{arrows.meta,positioning,calc,decorations.pathreplacing,shapes.arrows}

\definecolor{ink}{HTML}{1F1E1D}
\definecolor{inkmute}{HTML}{6B6A65}
\definecolor{hairline}{HTML}{DDD8CF}
\definecolor{arrowgray}{HTML}{B8B3A8}

\definecolor{accent}{HTML}{27467C}      
\definecolor{vocc}{HTML}{27467C}        
\definecolor{vocM}{HTML}{93A2BE}
\definecolor{vocL}{HTML}{DDE3EC}
\definecolor{rollc}{HTML}{D2533E}       
\definecolor{rollM}{HTML}{E8A99E}
\definecolor{rollL}{HTML}{F7E0DC}

\definecolor{stone}{HTML}{8F8C84}
\definecolor{stoneM}{HTML}{C2BFB7}
\definecolor{stoneL}{HTML}{E7E4DD}
\definecolor{ivory}{HTML}{F6F3EC}       
\definecolor{findingbg}{HTML}{F3F2EE}   
\definecolor{findingborder}{HTML}{E2DFD7}

\colorlet{dblue}{accent}
\colorlet{lblue}{vocM}
\colorlet{pblue}{vocL}
\colorlet{pblueice}{findingbg}
\colorlet{drose}{rollc}
\colorlet{lrose}{rollM}
\colorlet{prose}{rollL}
\colorlet{damber}{rollc}
\colorlet{lamber}{rollM}
\colorlet{pamber}{rollL}
\colorlet{dmint}{accent}
\colorlet{lmint}{vocM}
\colorlet{pmint}{vocL}
\colorlet{dgray}{inkmute}
\colorlet{lgray}{stone}
\colorlet{pgray}{stoneL}
\colorlet{panelbg}{ivory}
\colorlet{headtint}{findingbg}
\colorlet{ourstint}{ivory}
\colorlet{fgmuteline}{hairline}

\colorlet{batchc}{rollc}
\colorlet{posc}{vocc}
\colorlet{oursC}{ink}
\colorlet{dlav}{inkmute}

\usepackage{dwc_arxiv}
\usepackage{hyperref}
\usepackage[capitalize,noabbrev]{cleveref}
\hypersetup{
  colorlinks=true,
  citecolor=accent,
  linkcolor=accent,
  urlcolor=accent,
  pdftitle={Distillation Without Completion: Decoupling On-Policy Distillation from Full Vocabularies and Full Rollouts},
  pdfauthor={Yuyang Zhang, Yuxin Li}
}
\providecommand{\doi}[1]{\href{https://doi.org/#1}{doi:\nolinkurl{#1}}}

\newcommand{\method}{DWC}
\newcommand{\V}{\mathcal V}

\newcommand{\KL}{D_{\mathrm{KL}}}

\providecommand{\colr}{{\color{batchc}r}}
\providecommand{\colc}{{\color{posc}c}}

\newtheorem{proposition}{Proposition}

\theoremstyle{remark}

\definecolor{tablerule}{HTML}{DAD5CB}
\newcommand{\leantable}[1][\small]{%
  \vspace{4pt}\centering#1%
  \renewcommand{\arraystretch}{1.26}%
  \setlength{\aboverulesep}{0pt}\setlength{\belowrulesep}{0pt}%
  \setlength{\heavyrulewidth}{0.085em}\setlength{\lightrulewidth}{0.045em}\setlength{\cmidrulewidth}{0.04em}%
  \arrayrulecolor{ink}}
\newcommand{\softmidrule}{\arrayrulecolor{tablerule}\midrule\arrayrulecolor{ink}}
\newcommand{\softcmidrule}[1]{\arrayrulecolor{tablerule}\cmidrule(lr){#1}\arrayrulecolor{ink}}
\newcommand{\oursrow}{}
\newcommand{\oursname}{\textcolor{oursC}{\textbf{\method{}}}}
\newcommand{\headrow}{}
\newcommand{\tabmuted}[1]{\textcolor{inkmute}{#1}}
\newcommand{\relcell}[1]{\textit{\textcolor{accent}{#1}}}
\newcommand{\relneg}[1]{\textit{\textcolor{inkmute}{#1}}}
\newcommand{\cmark}{\textcolor{ink}{\checkmark}}
\newcommand{\xmark}{\textcolor{inkmute!55}{--}}

\newcommand{\tabhs}{\rule[-0.95ex]{0pt}{3.25ex}}
\newcommand{\tabsh}{\rule[-0.55ex]{0pt}{2.40ex}}
\newcommand{\up}{\,{\scriptsize\textcolor{inkmute}{$\uparrow$}}}
\newcommand{\dn}{\,{\scriptsize\textcolor{inkmute}{$\downarrow$}}}
\newcommand{\tabnote}[1]{\par\vspace{4pt}\noindent\parbox{\textwidth}{\raggedright\footnotesize\textcolor{inkmute}{#1}}}
\newcolumntype{L}{>{\raggedright\arraybackslash}X}
\newcolumntype{R}{>{\raggedleft\arraybackslash}X}
\newcolumntype{Y}{>{\centering\arraybackslash}X}


\begin{document}

\leantitleblock
  {Distillation Without Completion: Decoupling On-Policy Distillation from Full Vocabularies and Full Rollouts}
  {Yuyang Zhang\textsuperscript{*,\textdagger}\qquad Yuxin Li\textsuperscript{*}}
  {University of Science and Technology of China}
  {\textsuperscript{*}Equal contribution.\quad \textsuperscript{\textdagger}Corresponding author.\quad \texttt{\textcolor{accent}{\{yuyzhang027,yuxinli118\}@gmail.com}}}

\begin{abstract}
On-policy distillation (OPD) trains a student language model on its own rollouts with teacher supervision, mitigating train--inference mismatch. Standard OPD evaluates full-vocabulary KL at every token and, inheriting the episode loop of reinforcement learning, waits for every rollout to finish before updating. Yet neither constraint is inherent to OPD: a small set of sampled candidates suffices for teacher supervision, and causal teacher feedback depends only on the current prefix, allowing updates without waiting for completion. We introduce \textbf{Distillation Without Completion (\method{})}, which decouples OPD updates from both full vocabularies and full rollouts to improve token training efficiency without degrading quality. On the vocabulary side, \method{} computes restricted reverse KL over a student-sampled candidate subset, eliminating dense output projections for both teacher and student. On the rollout side, \method{} submits fixed-length windows early, trims long tails via random stopping, and reuses recomputed prefixes for cheap extra supervision. Across multi-update windows, lagged synchronization with sync-boundary termination avoids cross-version KV-cache rebuilds. On a single H100, \method{} raises supervised token throughput by $34.2\%$ over Full OPD ($3{,}778$ vs.\ $2{,}814~\text{obs/GPU-s}$), completes math reasoning distillation $1.84\times$ faster ($2.92$ vs.\ $5.36$\,h), and lifts six-benchmark macro-average accuracy from $53.41\%$ to $54.11\%$.
\par\vspace{5pt}\noindent{\footnotesize\textcolor{ink}{\faGlobe}\hspace{4.5pt}\url{https://dwe-lab.github.io/DWC/}\qquad\textcolor{ink}{\faGithub}\hspace{4.5pt}\url{https://github.com/dwe-lab/DWC}}
\end{abstract}

\vspace{-8pt}
\noindent\begin{minipage}{\textwidth}
\centering
\includegraphics[width=0.96\textwidth]{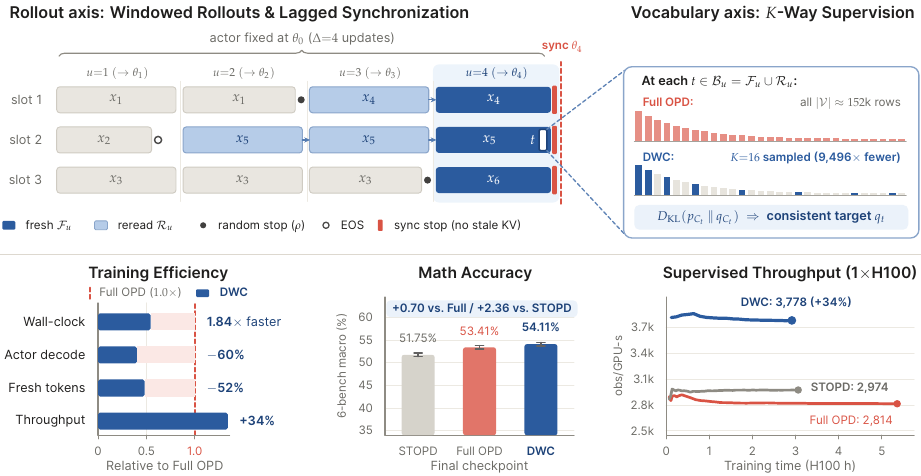}
\vspace{-3pt}
\captionof{figure}{\textbf{\method{} execution trace and single-H100 results.} \textbf{Top left:} Three rollout slots advance prompts $x_1$--$x_6$ in $S$-token windows (one per update illustrated) while the actor stays at $\theta_0$ ($\Delta{=}4$) and the learner updates $\theta_1\!\to\!\theta_4$. In $u{=}4$ (shaded), active prompts supply fresh tokens $\mathcal{F}_u$ (dark blue) and reread prefixes $\mathcal{R}_u$ (light blue, arrows); gray segments retired via EOS ($\circ$) or random stops ($\bullet$), and the red \texttt{sync}\,$\theta_4$ wall ends remaining rollouts before syncing weights. \textbf{Top right:} At supervised token $t \in \mathcal{B}_u$ (white slice in $x_5$), \method{} evaluates KL on $K{=}16$ sampled candidates $C_t$ instead of $|\mathcal{V}|\!\approx\!152\text{k}$ rows, keeping target $q_t$ consistent. \textbf{Bottom:} Qwen3-4B-Instruct-2507 $\to$ Qwen3-1.7B on 12,800 DAPO-Math prompts (1$\times$H100): efficiency relative to Full OPD (left), six-benchmark math average (center, with standard-error bars), and cumulative supervised throughput over wall-clock time (right).}
\label{fig:motivation}
\end{minipage}

\clearpage
\section{Introduction}
\label{sec:intro}

On-policy distillation (OPD)~\citep{agarwal2024gkd,gu2024minillm,lu2025opd,he2026sweopd} has become an effective approach for transferring capabilities from a stronger teacher to a student language model. By supervising the student on its own rollouts, OPD mitigates the distribution mismatch between training and inference. However, unlike offline distillation, standard OPD generates fresh rollouts and scores them with the teacher at every update, which becomes computationally expensive for modern language models~\citep{yang2025qwen3,deepseek2025r1} with long responses and large vocabularies.

\begin{wrapfigure}{r}{0.48\textwidth}
  \vspace{-8pt}
  \centering
  \includegraphics[width=0.47\textwidth]{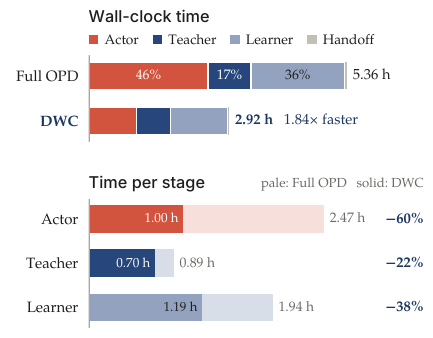}
  \vspace{-4pt}
  \caption{\textbf{Single-H100 runtime breakdown.} Over 12,800 DAPO-Math prompts, Full OPD spends $46\%$ of its $5.36$\,h budget on actor decoding, $17\%$ on teacher scoring, and $36\%$ on learner updates (top). Decoupling both axes in \method{} compresses every stage---actor ($-60\%$), teacher ($-22\%$), and learner ($-38\%$, bottom)---cutting total runtime by $1.84\times$ to $2.92$\,h.}
  \label{fig:intro-diag}
  \vspace{-8pt}
\end{wrapfigure}

To see where this cost arises, consider an OPD update over a batch $\mathcal{B}_u$ of token positions from student rollouts:
\begin{equation}
\begin{tikzpicture}[baseline=(lhs.base), every node/.style={inner sep=0pt, outer sep=0pt}]
  \node[anchor=base west] (lhs) at (0,0) {$g_u=$};
  \node[anchor=base west, text=batchc] (outer) at ([xshift=3pt]lhs.base east)
    {$\displaystyle\frac{1}{|\mathcal{B}_u|}\sum_{t\in\mathcal{B}_u}$};
  \node[anchor=base west] (grad) at ([xshift=2pt]outer.base east) {$\nabla_\theta$};
  \node[anchor=base west, text=posc] (inner) at ([xshift=2pt]grad.base east)
    {$\displaystyle\sum_{v\in\V}p_t(v)\log\frac{p_t(v)}{q_t(v)}$};
  \coordinate (y) at ([yshift=-3.5pt]outer.south);
  \draw[batchc, line width=0.45pt]
    ([yshift=1.8pt]outer.west |- y) -- (outer.west |- y) -- (outer.east |- y) -- ++(0,1.8pt);
  \draw[posc, line width=0.45pt]
    ([yshift=1.8pt]inner.west |- y) -- (inner.west |- y) -- (inner.east |- y) -- ++(0,1.8pt);
  \node[anchor=north, font=\scriptsize\sffamily, text=batchc]
    at ([yshift=-2.8pt]outer.center |- y) {rollout axis $\mathcal{B}_u$};
  \node[anchor=north, font=\scriptsize\sffamily, text=posc]
    at ([yshift=-2.8pt]inner.center |- y) {vocabulary axis $\ell_t$};
\end{tikzpicture}
\label{eq:opd}
\end{equation}
where $p_t$ and $q_t$ are the student and teacher next-token distributions over the vocabulary $\V$. Each update involves three roles: an \emph{actor} decodes student rollouts, a frozen \emph{teacher} scores the visited prefixes, and a \emph{learner} updates the student parameters $\theta$. In our single-H100 math distillation run, they account for $46\%$, $17\%$, and $36\%$ of Full OPD's $5.36$\,h budget, respectively (\cref{fig:intro-diag}). Along the \vocpill{vocabulary axis} $\ell_t$, standard OPD evaluates all $|\V|$ logits for both teacher and learner and differentiates the full student output head at every position. Along the \rollpill{rollout axis} $\mathcal{B}_u$, it waits for the actor to decode every rollout to completion before updating $\theta$. Every update therefore pays both the per-token cost of full-vocabulary projection and the completion latency of the longest rollout. Are these costs inherent to on-policy distillation?

Neither cost is required by on-policy distillation itself. Teacher supervision need not cover the full vocabulary, since a few top-$k$ or sampled tokens per position already suffice for effective distillation~\citep{li2026rethinking,huang2026taopd,yang2026resopd,anshumann2025sparse,lu2025opd}. Nor does each update need to wait for complete rollouts. Standard OPD inherits its training loop from reinforcement learning (RL)~\citep{lu2025opd}, treating teacher feedback like a reward that is collected only once each response finishes. Unlike a reward, however, the teacher target $q_t$ depends only on the current prefix, so every prefix can be learned from as soon as it is generated.

Based on these insights, we introduce \textbf{Distillation Without Completion (\method{})} (\cref{fig:motivation}), which decouples OPD updates from both full vocabularies and full rollouts through three coupled mechanisms (\cref{fig:overview}). On the \vocpill{vocabulary axis}, \textbf{$K$-way supervision} (\cref{sec:kway}) matches the teacher's conditional distribution via restricted reverse KL over $K$ student-sampled candidates per position, eliminating dense $|\V|$-way projections in both teacher scoring and student training while remaining consistent with the full-vocabulary teacher distribution $q_t$ (\cref{prop:consistency}). On the \rollpill{rollout axis}, \textbf{windowed rollouts} (\cref{sec:windows}) submit fixed $S$-token windows without waiting for completion and trim long tails by random stopping, while pre-sampled prefix reuse turns the resulting prefix recomputation into additional $K$-way supervision at the cost of a $K$-row projection. Following asynchronous RL~\citep{piche2025pipelinerl,fu2025areal}, \textbf{lagged synchronization} (\cref{sec:async}) trades a small policy lag for efficiency, letting one actor version serve several updates and terminating unfinished rollouts at each synchronization to avoid KV-cache rebuilds under new weights. Together, these mechanisms raise supervised token throughput on a single H100 by $34.2\%$ ($3{,}778$ vs.\ $2{,}814~\text{obs/GPU-s}$) while cutting actor, teacher, and learner time by $60\%$, $22\%$, and $38\%$ (\cref{fig:intro-diag}).

Our main contributions are as follows:
\begin{itemize}[leftmargin=1.4em,itemsep=3pt,topsep=4pt,parsep=0pt]
  \item \textbf{A unified framework for efficient OPD.} We introduce Distillation Without Completion (\method{}), which decouples OPD updates from both full vocabularies and full rollouts. Token windows with $K$-way supervision provide a smaller training unit, allowing \method{} to form batches by token count without waiting for the longest rollout to finish.
  \item \textbf{Algorithm--system co-design.} We develop a windowed OPD training loop with bounded policy lag between the actor and learner. By allowing a single actor policy to supply multiple learner updates, \method{} enables unfinished rollouts to span training batches without rebuilding their KV caches. When processing subsequent windows, \method{} further exploits the prefix representations already computed by the teacher and learner to obtain additional $K$-way supervision at low marginal cost.
  \item \textbf{Empirical validation.} Distilling Qwen3-4B-Instruct-2507 into Qwen3-1.7B~\citep{yang2025qwen3} over 12,800 DAPO-Math prompts~\citep{yu2025dapo} on a single H100, \method{} delivers $34.2\%$ higher supervised token throughput ($3{,}778$ vs.\ $2{,}814~\text{obs/GPU-s}$, counting fresh and reused token supervisions) and $1.84\times$ end-to-end speedup ($2.92$ vs.\ $5.36$\,h) alongside $0.70$ points higher six-benchmark accuracy ($54.11\%$ vs.\ $53.41\%$). The gains carry over to code generation and science reasoning, with $2.06\times$ and $1.48\times$ speedups at comparable accuracy (Appendix~\ref{app:cross-domain}). A five-stage cumulative ablation and exact volume--throughput factorization quantify each component's contribution along both axes and show that every intermediate ablation variant stays above Full OPD ($53.79\%$--$54.23\%$).
\end{itemize}

\section{Preliminaries}
\label{sec:prelim}

\paragraph{On-policy distillation.}
OPD~\citep{agarwal2024gkd} trains a student policy $\pi_\theta$ to match a fixed teacher $\pi_{\mathrm{T}}$ on responses generated by the student. Given a prompt $x \sim \mathcal{D}$, the student autoregressively samples a response $y = (y_1, \ldots, y_{L_y}) \sim \pi_\theta(\cdot \mid x)$ of length $L_y$. At position $t$, the causal prefix is $s_t = (x, y_{<t})$. The student and teacher assign next-token probabilities $p_t(v) = \pi_\theta(v \mid s_t)$ and $q_t(v) = \pi_{\mathrm{T}}(v \mid s_t)$ over a shared vocabulary $\V$.

Standard OPD minimizes a per-position divergence $\ell_t$---commonly reverse KL~\citep{gu2024minillm,li2026rethinking,huang2026taopd}---averaged over a batch $\mathcal{B}_u$ of token positions from student rollouts at update $u$:
\begin{equation}
  \mathcal{L}_u(\theta) = \frac{1}{|\mathcal{B}_u|} \sum_{t \in \mathcal{B}_u} \ell_t(\theta), \qquad
  \ell_t(\theta) = \KL(p_t \,\Vert\, q_t) = \sum_{v \in \V} p_t(v)\log\frac{p_t(v)}{q_t(v)}.
\label{eq:prelim-opd}
\end{equation}
Gradients are computed with respect to $\theta$ while the sampled responses are held fixed, yielding the update $g_u = \nabla_\theta \mathcal{L}_u(\theta)$ in \cref{eq:opd}.

\paragraph{Output-head computation.}
At prefix $s_t$, the student and teacher produce final hidden states $\mathbf{h}^{\mathrm{S}}_t \in \mathbb{R}^{d_{\mathrm{S}}}$ and $\mathbf{h}^{\mathrm{T}}_t \in \mathbb{R}^{d_{\mathrm{T}}}$. Their output heads $W^{\mathrm{S}} \in \mathbb{R}^{|\V| \times d_{\mathrm{S}}}$ and $W^{\mathrm{T}} \in \mathbb{R}^{|\V| \times d_{\mathrm{T}}}$ map these states to student logits $\mathbf{z}_t = W^{\mathrm{S}}\mathbf{h}^{\mathrm{S}}_t$ and teacher logits $\bm{\tau}_t = W^{\mathrm{T}}\mathbf{h}^{\mathrm{T}}_t$, giving $p_t = \operatorname{softmax}(\mathbf{z}_t)$ and $q_t = \operatorname{softmax}(\bm{\tau}_t)$. Evaluating $\ell_t$ requires computing and normalizing all $|\V|$ logits for both models. In addition, the student backward pass computes dense output-head products:
\begin{equation}
  \nabla_{\mathbf{h}^{\mathrm{S}}_t}\ell_t = (W^{\mathrm{S}})^\top \nabla_{\mathbf{z}_t}\ell_t, \qquad
  \nabla_{W^{\mathrm{S}}}\ell_t = \bigl(\nabla_{\mathbf{z}_t}\ell_t\bigr)(\mathbf{h}^{\mathrm{S}}_t)^\top.
\label{eq:head-backward}
\end{equation}
For a batch of $N$ positions, the teacher output head requires $O(N|\V|d_{\mathrm{T}})$ forward arithmetic, and the student output head requires $O(N|\V|d_{\mathrm{S}})$ arithmetic across the forward and backward passes.

\paragraph{Rollout batching, KV caches, and causal prefixes.}
Each OPD update involves three roles: an \emph{actor} that decodes responses from the student weights, a frozen \emph{teacher} that scores each visited prefix, and a \emph{learner} that differentiates $\mathcal{L}_u(\theta)$ to update the student parameters $\theta$. If actor weights are updated while a rollout is still unfinished, its KV cache becomes stale; keeping prefix states exact requires a \emph{cross-version KV rebuild}. Standard OPD avoids mid-rollout weight switches by decoding every response to end-of-sequence (EOS) or a length cap before placing all of its positions into $\mathcal{B}_u$. Every update therefore waits for the longest response in the batch and pays growing autoregressive attention cost along long tails. The teacher supervision itself is causal: $q_t$ depends only on the current prefix $s_t$, not on future tokens or on whether the response has finished. Standard OPD thus combines dense $|\V|$-way output-head arithmetic at every supervised position with full-rollout completion latency at every update.

\section{Distillation Without Completion (\method{})}
\label{sec:method}

\begin{figure}[!ht]
\centering
\includegraphics[width=\linewidth]{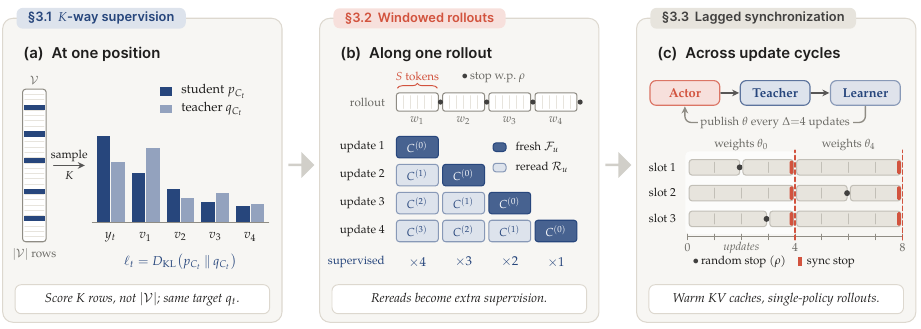}
\vspace{-4pt}
\caption{\textbf{Overview of \method{}.} (a) At each position (\cref{sec:kway}), both models project only the generated token $y_t$ and $K-1$ student-sampled candidates ($K=5$ illustrated), matching the teacher distribution restricted to $C_t$. (b) One rollout (\cref{sec:windows}) is decoded in $S$-token windows with stopping probability $\rho$ at each boundary (one window per update illustrated). Each update trains the fresh window with primary set $C^{(0)}$ and supervises reread prefix positions with their next spare pre-sampled set $C^{(m)}$. (c) Across update cycles (\cref{sec:async}), holding actor weights fixed across $\Delta$ batches ($\Delta=4$ illustrated) preserves rollout KV caches. At weight adoption, sync-boundary termination ends remaining active rollouts instead of rebuilding stale KV caches.}
\label{fig:overview}
\end{figure}

\method{} decouples on-policy distillation from both full vocabularies and full rollouts through three coupled components (\cref{fig:overview}a--c). At each position, \textbf{$K$-way supervision} (\cref{sec:kway}) restricts teacher and learner output heads to $K$ student-sampled candidates. Along each sequence, \textbf{windowed rollouts} (\cref{sec:windows}) submit fixed-length windows instead of full responses, using random stopping to trim long tails and prefix reuse to supervise reread prefixes. Across each update cycle, \textbf{lagged synchronization} (\cref{sec:async}) holds actor weights fixed across $\Delta$ updates to keep KV caches valid and ends unfinished rollouts at weight adoption to avoid rebuilding them.

\subsection{\texorpdfstring{$K$}{K}-Way Supervision}
\label{sec:kway}

\paragraph{Student-sampled candidate sets.}
To eliminate dense $|\V|$-way output projections during teacher scoring and learner training, \method{} replaces full-vocabulary KL with conditional matching over a $K$-token candidate set $C_t$. Because the actor already computes its next-token distribution $p_t^{\mathrm{actor}}$ at each generated position $t$ to sample $y_t$, \method{} forms $C_t$ from $y_t$ together with $K-1$ distinct alternatives drawn without replacement from $p_t^{\mathrm{actor}}$, favoring high-probability tokens while giving every token pair in $\V$ positive co-occurrence probability.

\paragraph{Restricted reverse KL.}
Rather than matching the full next-token distribution at every position, \method{} matches the teacher's relative preferences among a few candidates. On $C_t$, the learner minimizes the reverse KL between the student and teacher distributions renormalized to $C_t$:
\begin{equation}
  \ell_t=\KL\big(p_{C_t}\,\|\,q_{C_t}\big),\qquad
  p_{C}(v)=\frac{p_t(v)}{\sum_{v'\in C}p_t(v')}=\frac{\exp(z_{t,v})}{\sum_{v'\in C}\exp(z_{t,v'})}\quad(v \in C),
  \label{eq:loss}
\end{equation}
with $q_{C}$ defined identically from $\bm{\tau}_t$. Using the reverse direction follows common OPD practice~\citep{gu2024minillm,lu2025opd,li2026rethinking,huang2026taopd}, encouraging mode-seeking updates over tokens the student proposes. Matching on subsets still recovers the full target. Since the actor assigns positive probability to every token, the candidate sets connect all of $\V$, and the expected loss $\mathbb E_{C_t}[\KL(p_{C_t}\,\|\,q_{C_t})]$ vanishes if and only if $p_t = q_t$ (\cref{prop:consistency}).

This objective never leaves the candidate set. Because both distributions are normalized over $C_t$ alone, $\ell_t$ and its gradient depend only on the $K$ indexed logits of each model, so neither teacher scoring nor learner training touches the rest of the vocabulary. On $C_t$, the exact logit gradient is $\mathbf{g}_{C_t} = \nabla_{\mathbf{z}_{C_t}}\ell_t = p_{C_t} \odot \big((\log p_{C_t} - \log q_{C_t}) - \ell_t\mathbf{1}\big)$ (\cref{prop:kway-grad}), which vanishes outside $C_t$ so the student's output-head backward pass reduces to the $K$ indexed rows:
\begin{equation}
  \nabla_{\mathbf{h}^{\mathrm{S}}_t}\ell_t = (W^{\mathrm{S}}_{C_t})^\top \mathbf{g}_{C_t}, \qquad
  \nabla_{W^{\mathrm{S}}_{C_t}}\ell_t = \mathbf{g}_{C_t}(\mathbf{h}^{\mathrm{S}}_t)^\top,
\label{eq:sparse-bwd}
\end{equation}
where $\mathbf{z}_{C_t}$ and $W^{\mathrm{S}}_{C_t}$ denote the student logits and output-head rows restricted to $C_t$.

\paragraph{Complexity.}
$K$-way supervision reduces output-head cost by a factor of $|\V|/K$ for both models. Across $N$ supervised positions, teacher and learner output-head arithmetic drops from $O(N|\V|d_{\mathrm{T}})$ and $O(N|\V|d_{\mathrm{S}})$ to $O(NKd_{\mathrm{T}})$ and $O(NKd_{\mathrm{S}})$, which amounts to $9{,}496\times$ fewer projected rows for Qwen3 ($|\V|=151{,}936$) at $K=16$.

\subsection{Windowed Rollouts}
\label{sec:windows}

\method{} submits rollouts in fixed-length windows rather than as complete responses. Because the teacher target $q_t$ depends only on the current prefix (\cref{sec:prelim}), a rollout can contribute supervision before it finishes. Submitting after every token would incur excessive actor--learner handoff and prefix recomputation, while waiting for complete rollouts stalls every update on the longest rollout. Fixed-length windows strike a balance between the two. The actor decodes $R$ rollouts concurrently, one per \emph{slot}, and divides each rollout into consecutive $S$-token \emph{windows}. Completed windows are \emph{sealed} into a fresh-token batch $\mathcal F_u$ of $N_{\mathrm{fresh}}$ tokens for update $u$. At each window boundary, a rollout either stops and frees its slot for a new prompt (\cref{sec:stopping}), or continues with the next window. When a rollout carries over into a later batch, the teacher and learner recompute its prefix, and \method{} reuses it for extra supervision (\cref{sec:reuse}).

\subsubsection{Random Stopping}
\label{sec:stopping}

Windowing lets a rollout submit supervision before it finishes, but this comes at the extra cost of resuming every rollout that continues across updates. The actor re-encodes its prefix whenever new weights invalidate its KV cache, and the teacher and learner recompute the prefix in every later update, so the cost of continuing grows with rollout length. \method{} therefore stops each active rollout at a completed window boundary with probability $\rho$, before EOS or the length cap, and admits a new prompt into the freed slot. For a rollout whose natural completion spans $J$ windows, the realized window count $W$ satisfies
\begin{equation}
  \Pr(W \ge j \mid J) = (1 - \rho)^{j-1} \quad (1 \le j \le J), \qquad
  \mathbb E[W \mid J] = \frac{1 - (1 - \rho)^J}{\rho}.
  \label{eq:window-stop}
\end{equation}

Stopping mostly removes long tails, which are costly and of limited value. Because attention cost grows with prefix length, the modeled causal attention area of a rollout scales as $W(W+1)/2$, so stopping reduces it faster than the token count (\cref{prop:stopping}). Meanwhile, OPD supervision is most informative on early prefixes and weakens along long tails~\citep{xie2026position,liu2026prefixteach}. Random stopping nonetheless keeps the tail reachable. Each window $j \le J$ survives with positive probability $(1-\rho)^{j-1}$, so late prefixes still receive supervision while the per-prefix target $q_t$ is unchanged.

\subsubsection{Pre-Sampled Prefix Reuse}
\label{sec:reuse}

Even with random stopping, many rollouts continue across updates, and the teacher and learner recompute their prefixes in every later update. This recomputation is already paid for, so its results need not be wasted. \method{} therefore performs \textbf{prefix reuse}. The recomputed hidden states at earlier positions already provide everything the $K$-way loss requires, so each reread prefix position can be supervised again under the current parameters at the cost of a single $K$-row output-head pass. Update $u$ thus trains on both the fresh tokens $\mathcal F_u$ and the reread prefix positions $\mathcal R_u$:
\begin{equation}
  \mathcal L_u(\theta) = \frac{1}{|\mathcal B_u|}\sum_{t \in \mathcal B_u}\KL\big(p_{C_t}\,\|\,q_{C_t}\big), \qquad \mathcal B_u = \mathcal F_u \cup \mathcal R_u,
  \label{eq:batchloss}
\end{equation}
where $C_t$ is the candidate set assigned to position $t$.

Each revisit uses a new candidate set to cover more of the vocabulary, yet after decoding no component holds a full next-token distribution to sample from, since the teacher and learner compute only $K$ logits per position. \method{} therefore extends $K$-way sampling at decoding time. When the actor samples token $t$, it also draws $M+1$ candidate sets $\{C_t^{(0)}, \dots, C_t^{(M)}\}$ from $p_t^{\mathrm{actor}}$, where $M$ is the maximum number of revisits, each combining the anchor $y_t$ with $K-1$ alternatives drawn without replacement. The first update that supervises token $t$ uses $C_t^{(0)}$, and each later update that rereads it uses the next unused set $C_t^{(m)}$ on the already-computed hidden states $\mathbf{h}^{\mathrm{T}}_t, \mathbf{h}^{\mathrm{S}}_t$, so $\mathcal R_u$ contains every reread position with an unused set. These sets remain valid even though they were drawn under earlier actor weights, because \cref{prop:consistency} depends on the proposal only through connectivity. For a rollout spanning $U \le M+1$ updates, tokens sealed in update $i$ receive $U-i+1$ distinct $K$-way supervisions under progressively updated parameters (\cref{fig:overview}b).

\subsection{Lagged Synchronization}
\label{sec:async}

In \cref{sec:windows}, we introduced windowed rollouts, which submit supervision before they finish, and combined them with random stopping and prefix reuse to keep decoding short and recomputation useful. However, rollouts that span multiple updates conflict with synchronous weight publication. In synchronous OPD, every learner update immediately publishes new weights to the actor ($\Delta=1$), which invalidates the KV caches of all unfinished rollouts and forces the actor to re-encode their prefixes, on top of a weight handoff per update. \method{} therefore decouples weight publication from individual updates. It runs in $\Delta$-update cycles that keep actor weights fixed within each cycle (\cref{sec:lag}) and ends unfinished rollouts at each cycle boundary (\cref{sec:sync-stop}), eliminating cross-version KV rebuilds while publishing weights $\Delta$ times less often (\cref{fig:overview}c and \cref{alg:method}).

\subsubsection{\texorpdfstring{$\Delta$}{Delta}-Lagged Updates}
\label{sec:lag}

Within each cycle, the actor holds its weights fixed while producing $\Delta$ fresh-token batches, which the teacher and learner then consume in $\Delta$ sequential updates. Fixed actor weights keep rollout KV caches valid throughout the cycle and reduce weight publications by a factor of $\Delta$, at the price of a policy lag of at most $\Delta-1$ updates. The lag leaves the teacher target $q_t$ unaffected, since it depends only on the prefix, while the learner always evaluates $p_{C_t}$ under its current parameters.

\subsubsection{Sync-Boundary Termination}
\label{sec:sync-stop}

Lagging only postpones the invalidation. At the end of each cycle, the actor adopts the updated weights, and the KV caches of still-active rollouts become stale. Rather than rebuilding them, \method{} terminates these rollouts at the sync boundary, once all $\Delta$ batches are sealed, and starts new prompts under the updated weights. This rule yields three properties:
\begin{enumerate}[leftmargin=1.4em,itemsep=2pt,topsep=3pt,parsep=0pt]
  \item \emph{Zero cross-version KV rebuilds:} the actor never re-encodes unfinished prefixes across weight switches.
  \item \emph{Single-policy rollouts:} every rollout is generated under a single actor weight version.
  \item \emph{Bounded revisit count:} every rollout spans at most $\Delta$ updates within a cycle, so any token is reread at most $\Delta-1$ times.
\end{enumerate}
Accordingly, $M = \Delta - 1$ spare candidate sets per token cover every prefix revisit (\cref{prop:pool-closure}). Sync-boundary termination also acts as a second stopping rule, ending rollouts that would otherwise continue into the next cycle.

\subsection{Efficiency Analysis}
\label{sec:complexity}

\method{} reduces cost along both axes of \cref{eq:opd}. On the vocabulary axis, $K$-way supervision cuts output-head arithmetic by a factor of $|\V|/K$ for both models (\cref{sec:kway}). On the rollout axis, windowing, stopping, and lagged synchronization shorten decoding and avoid cross-version KV rebuilds, while prefix reuse adds supervision without extra backbone passes. The only additional state is $(M+1)K$ candidate token IDs per fresh token.

To relate these effects to end-to-end training time, we measure efficiency by supervised token throughput. Let $N_{\mathrm{obs}} = F + \text{Reused}$ count all conditional supervision events in a run, where $F$ is the number of fresh generated tokens and $\text{Reused}$ is the number of prefix revisits. Supervised token throughput is $N_{\mathrm{obs}}/T_{\mathrm{total}}$, reported in observations per GPU-second (obs/GPU-s). Relative to Full OPD, we define the observation volume $\colr = N_{\mathrm{obs}} / N_{\mathrm{obs}}^{\text{Full}}$ and the per-observation cost $\colc = (T_{\mathrm{total}}/N_{\mathrm{obs}}) / (T_{\mathrm{Full}}/N_{\mathrm{obs}}^{\text{Full}})$, so throughput scales by $1/\colc$. Wall-clock speedup then factors exactly as
\begin{equation}
  \mathrm{Speedup} = \frac{T_{\mathrm{Full}}}{T_{\mathrm{total}}} = \frac{1}{\colr\colc}.
  \label{eq:rc}
\end{equation}
Reducing the supervision volume and reducing the cost per observation thus compound into an end-to-end speedup of $1/(\colr\colc)$. The full training loop is summarized in \cref{alg:method}.

\section{Experiments}
\label{sec:exp}

We evaluate \method{} on mathematical reasoning, code generation, and science reasoning. This section focuses on mathematics, and results on the other two domains appear in Appendix~\ref{app:cross-domain}.

\subsection{Experimental Setup}
\label{sec:exp-setup}

\paragraph{Models and data.}
We distill Qwen3-4B-Instruct-2507 into Qwen3-1.7B~\citep{yang2025qwen3} in non-thinking mode (direct responses without \texttt{<think>} chains) on 12,800 prompts from DAPO-Math~\citep{yu2025dapo}. Prompts are capped at $1{,}024$ tokens and responses at $7{,}168$ tokens, giving a total context of $L_{\mathrm{ctx}} = 8{,}192$ tokens.

\paragraph{Methods.}
We compare \method{} with two OPD methods, Full OPD and STOPD, and report the base student and the teacher as references. All training runs execute on a single NVIDIA H100 80GB GPU with identical student initialization, prompt order, optimizer (AdamW~\citep{loshchilov2019adamw}, constant learning rate $10^{-6}$), and rollout engine (vLLM~\citep{kwon2023vllm}, $R=128$ concurrent slots). Reported training wall-clock time excludes evaluation. \textbf{Full OPD} sets the quality target: following common practice~\citep{agarwal2024gkd,gu2024minillm}, it applies full-vocabulary reverse KL over complete rollouts, with $128$ prompts per update for $100$ updates. \textbf{STOPD}~\citep{zhang2026stopd} is a recent state-of-the-art method for efficient OPD. By randomly truncating rollouts and correcting the resulting bias with blockwise inverse-probability weighting (IPW), it substantially reduces decoding cost and training time. We reimplement it with the original sampled-token reverse KL and default block width of $128$, and use the first $10$ of $100$ updates as warmup. \method{} reduces cost along both axes. By default, it seals fresh-token batches of $N_{\mathrm{fresh}} = 5RS = 327{,}680$ tokens ($80$ updates over 12,800 prompts) and uses $S = L_{\mathrm{ctx}}/16 = 512$, $K=16$, $\rho=0.1$, and $\Delta=4$ with sync-boundary termination, so that $M = \Delta - 1 = 3$ (\cref{prop:pool-closure}).

\paragraph{Evaluation.}
We evaluate downstream performance on six math reasoning benchmarks: AIME24 and AIME25~\citep{maa2024aime,maa2025aime}, AMC23~\citep{maa2023amc,numina2024amc}, MATH500~\citep{hendrycks2021math,lightman2024verify}, OlympiadBench~\citep{he2024olympiadbench}, and Minerva~\citep{lewkowycz2022minerva}. We report the unweighted macro-average over the six benchmarks. All evaluations use identical BF16 vLLM decoding ($T=1.0$, $\text{top-}p=1.0$, $32{,}768$-token cap) and grading. Complete training and evaluation configurations appear in Appendix~\ref{app:impl}.

\subsection{Training Efficiency}
\label{sec:exp-main}

We first evaluate training efficiency on math distillation. \Cref{tab:efficiency} reports the throughput and end-to-end training time of each method over the same 12,800 prompts, and factors the speedup into observation volume $\colr$ and per-observation cost $\colc$ (\cref{eq:rc}). Stage-level timings appear in Appendix~\cref{tab:stage-runtime}.

\begin{table}[!ht]
\centering
\caption{\textbf{Single-H100 training efficiency over 12,800 DAPO-Math prompts.} Wall-clock speedup over Full OPD factors as $1/(\colr\colc)$ (\cref{eq:rc}), with total supervised observations $N_{\mathrm{obs}} = F + \text{Reused}$ ($54.27$M for Full OPD, $39.65$M for \method{}).}
\label{tab:efficiency}
\leantable[\footnotesize]
\setlength{\tabcolsep}{5pt}
\begin{tabularx}{\textwidth}{Lrrr>{\hspace{5pt}}rr>{\hspace{5pt}}rr}
\toprule
\headrow & \multicolumn{3}{c}{\footnotesize\textbf{Observation Volume ($\colr$)}} & \multicolumn{2}{c}{\footnotesize\textbf{Throughput ($1/\colc$)}} & \multicolumn{2}{c}{\footnotesize\textbf{End-to-End ($1/(\colr\colc)$)}} \tabsh\\
\arrayrulecolor{tablerule}\cmidrule(lr){2-4}\cmidrule(l{10pt}r){5-6}\cmidrule(l{10pt}r){7-8}\arrayrulecolor{ink}
\headrow \textbf{Method} & \textbf{Fresh $F$ (M)} & \textbf{Reused (M)} & $\bm{\colr}$ & \textbf{obs/GPU-s}\up & $\bm{\colc}$\dn & \textbf{Time (h)}\dn & \textbf{Speedup}\up \tabhs\\
\softmidrule
Full OPD & 54.27 & 0.00 & 1.00 & 2,814 & 1.00 & 5.36 & 1.00$\times$ \\
STOPD & 32.78 & 0.00 & 0.60 & 2,974 & 0.95 & 3.06 & 1.75$\times$ \\
\oursrow \oursname{} & 26.21 & 13.44 & 0.73 & \textbf{3,778} & \textbf{0.74} & \textbf{2.92} & \textbf{1.84$\times$} \\
\bottomrule
\end{tabularx}
\tabnote{Training time excludes evaluation. Bold marks the best value in each directional efficiency column.}
\end{table}

\method{} achieves both the shortest training time and the highest supervised token throughput. It finishes in $2.92$\,h, $1.84\times$ faster than Full OPD, cutting actor decoding time by $60\%$ and learner time by $38\%$ (\cref{fig:intro-diag}). Its throughput reaches $3{,}778~\text{obs/GPU-s}$, $34.2\%$ above Full OPD and $27.0\%$ above STOPD, and this advantage is sustained throughout training (Appendix~\ref{app:efficiency}).

The two efficient methods save time in different ways. STOPD mainly supervises fewer positions ($\colr = 0.60$), while each one costs nearly as much as in Full OPD ($\colc = 0.95$) because it still requires a newly decoded token and full-vocabulary normalization. \method{} reduces both terms ($\colr = 0.73$, $\colc = 0.74$), with $34\%$ of its observations coming from prefix reuse without new decoding. As a result, \method{} decodes $20.0\%$ fewer tokens than STOPD, delivers $21.0\%$ more supervision, and still finishes earlier ($2.92$ vs.\ $3.06$\,h).

\begin{finding}\label{find:efficiency}
\textbf{\method{} achieves the fastest training by jointly optimizing the vocabulary and rollout axes.} It reduces observation volume by $27\%$ ($\colr = 0.73$) and per-observation cost by $26\%$ ($\colc = 0.74$), for a $1.84\times$ end-to-end speedup over Full OPD.
\end{finding}

\subsection{Distillation Quality}
\label{sec:exp-quality}

We next evaluate downstream performance on mathematical reasoning. \Cref{tab:main} reports the accuracy of each method on the six benchmarks, with the base student and the teacher as references.

\begin{table}[!ht]
\centering
\caption{\textbf{Downstream mathematical reasoning accuracy (\%) at final checkpoints} (Qwen3-4B-Instruct-2507 $\to$ Qwen3-1.7B, 12,800 DAPO-Math prompts, $8{,}192$-token context). Macro-Avg averages all six benchmarks equally.}
\label{tab:main}
\leantable[\scriptsize]
\setlength{\tabcolsep}{3pt}
\begin{tabularx}{\textwidth}{Lrr>{\hspace{3pt}}rrrrrr>{\hspace{3pt}}r}
\toprule
\headrow & \multicolumn{2}{c}{\footnotesize\textbf{Efficiency}} & \multicolumn{3}{c}{\footnotesize\textbf{Competition}} & \multicolumn{3}{c}{\footnotesize\textbf{General}} & \footnotesize\textbf{Overall} \tabsh\\
\arrayrulecolor{tablerule}\cmidrule(lr){2-3}\cmidrule(l{5pt}r){4-6}\cmidrule(lr){7-9}\cmidrule(l{5pt}r){10-10}\arrayrulecolor{ink}
\headrow \textbf{Method} & \textbf{obs/GPU-s}\up & \textbf{Time (h)}\dn & \textbf{AIME24} & \textbf{AIME25} & \textbf{AMC23} & \textbf{MATH500} & \textbf{Olympiad} & \textbf{Minerva} & \textbf{Macro}\up \tabhs\\
\softmidrule
\tabmuted{Base (1.7B)} & \tabmuted{--} & \tabmuted{--} & \tabmuted{13.12} & \tabmuted{10.62} & \tabmuted{41.04} & \tabmuted{73.08} & \tabmuted{39.50} & \tabmuted{29.32} & \tabmuted{34.45} \\
\tabmuted{Teacher (4B)} & \tabmuted{--} & \tabmuted{--} & \tabmuted{65.00} & \tabmuted{48.12} & \tabmuted{86.60} & \tabmuted{94.75} & \tabmuted{72.69} & \tabmuted{44.72} & \tabmuted{68.65} \\
\softmidrule
Full OPD & 2,814 & 5.36 & 40.21 & 25.42 & 63.93 & 88.08 & 59.98 & 42.83 & 53.41 \\
STOPD & 2,974 & 3.06 & \textbf{40.42} & 22.92 & 65.36 & 86.98 & 58.46 & 36.35 & 51.75 \\
\oursrow \oursname{} & \textbf{3,778} & \textbf{2.92} & 39.79 & \textbf{27.08} & \textbf{66.04} & \textbf{88.50} & \textbf{60.39} & \textbf{42.88} & \textbf{54.11} \\
\bottomrule
\end{tabularx}
\tabnote{All methods use identical BF16 vLLM decoding and grading settings (Appendix~\ref{app:eval-config}). Base and teacher reference rows are muted. Bold marks the best distilled student per column.}
\end{table}

\method{} attains the highest macro-average among the three methods, $54.11\%$, which is $0.70$ points above Full OPD and $2.36$ points above STOPD. It exceeds Full OPD on five of the six benchmarks, with the largest gains on AMC23 ($+2.11$ points) and AIME25 ($+1.66$ points), and stays within $0.42$ points on AIME24.

\begin{figure}[!ht]
\centering
\vspace{-2pt}
\includegraphics[width=0.94\textwidth]{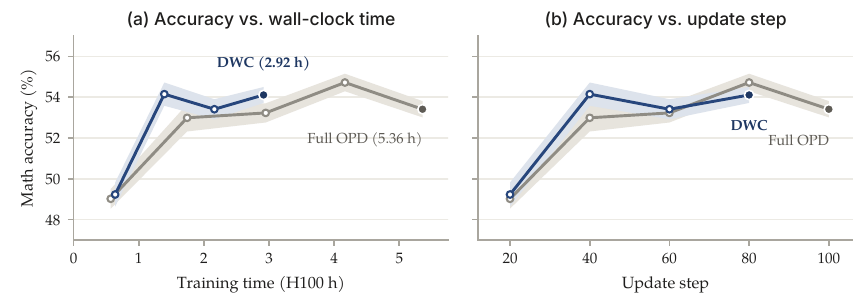}
\vspace{-2pt}
\caption{\textbf{Training trajectories across checkpoints (DAPO-Math).} Macro-average accuracy vs.\ (a) single-H100 hours and (b) update steps along the same \texttt{seed=42} training runs. Hollow markers are intermediate checkpoints; solid markers are final checkpoints. Shaded bands show the standard error.}
\label{fig:curves}
\end{figure}

\Cref{fig:curves} tracks macro-average accuracy across intermediate checkpoints. At equal training time, \method{} leads Full OPD from its second checkpoint to the end of its run. It reaches $54.15\%$ in $1.39$\,h, already above the final $53.41\%$ of Full OPD.

\begin{finding}\label{find:main}
\textbf{\method{} substantially improves training efficiency while achieving downstream performance competitive with Full OPD.} It reaches $54.11\%$ versus $53.41\%$ for Full OPD, exceeding it on five of the six benchmarks while matching Full OPD's final accuracy in under $1.4$\,h.
\end{finding}

\subsection{Ablation Study}
\label{sec:exp-ablation}

\begin{figure}[!ht]
\centering
\includegraphics[width=\textwidth]{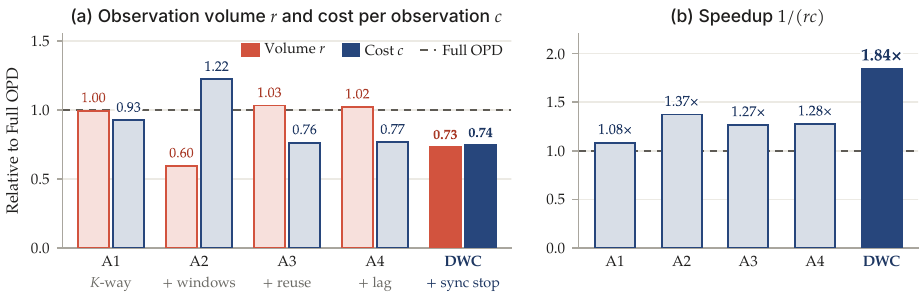}
\caption{\textbf{How each component changes observation volume and cost.} All values are relative to Full OPD (dashed lines), and the speedup is $1/(\colr\colc)$ (\cref{eq:rc}). Windowed rollouts (A2) lower $\colr$ but raise $\colc$. Prefix reuse (A3) brings $\colc$ down, and lagged synchronization with sync-boundary termination (A4, A5) then lowers $\colr$ while keeping $\colc$ low.}
\label{fig:rc}
\end{figure}

In this section, we evaluate the contribution of each component in \method{}. Starting from Full OPD, we add one component at a time: $K$-way supervision (\textbf{A1}), windowed rollouts with random stopping (\textbf{A2}), prefix reuse (\textbf{A3}), lagged synchronization (\textbf{A4}), and sync-boundary termination (\textbf{A5}, full \method{}). \Cref{tab:ablation} reports the efficiency and accuracy of each variant, and \cref{fig:rc} shows how each step changes $\colr$ and $\colc$. Stage timings and rollout termination statistics appear in Appendix~\ref{app:ablation}.

\begin{table}[!ht]
\centering
\caption{\textbf{Cumulative ablation from Full OPD to \method{}} (12,800 DAPO-Math prompts, single H100). Each row adds one component from \cref{sec:kway,sec:windows,sec:async}.}
\label{tab:ablation}
\leantable[\scriptsize]
\setlength{\tabcolsep}{2.2pt}
\begin{tabularx}{\textwidth}{l*{5}{Y}rrr@{\,}lrr}
\toprule
\headrow & \multicolumn{5}{c}{\textbf{Enabled components (\cref{sec:method})}} & \multicolumn{6}{c}{\textbf{Volume, efficiency, and accuracy}} \tabsh\\
\arrayrulecolor{tablerule}\cmidrule(lr){2-6}\cmidrule(l{4pt}r){7-12}\arrayrulecolor{ink}
\textbf{Variant} & \mbox{\textbf{$K$-way}} & \textbf{Win.+Stop} & \textbf{Reuse} & \textbf{Lag} & \textbf{Sync stop} & \textbf{$F$\,/\,Reuse (M)} & \textbf{Time (h)}\dn & \multicolumn{2}{c}{\textbf{obs/GPU-s}\up} & \textbf{Re-prefill (M)}\dn & \textbf{Macro}\up \tabhs\\
\softmidrule
Full OPD & \xmark & \xmark & \xmark & \xmark & \xmark & 54.3\,/\,\phantom{0}0.0 & 5.36 & 2,814 & & -- & 53.41 \\
A1 & \cmark & \xmark & \xmark & \xmark & \xmark & 54.0\,/\,\phantom{0}0.0 & 4.94 & 3,038 & {\scriptsize\relcell{(+8.0\%)}} & -- & 54.06 \\
A2 & \cmark & \cmark & \xmark & \xmark & \xmark & 32.3\,/\,\phantom{0}0.0 & 3.90 & 2,302 & {\scriptsize\relneg{($-$18.2\%)}} & 118.9 & 53.79 \\
A3 & \cmark & \cmark & \cmark & \xmark & \xmark & 32.1\,/\,23.9 & 4.23 & 3,683 & {\scriptsize\relcell{(+30.9\%)}} & 118.0 & \textbf{54.23} \\
A4 & \cmark & \cmark & \cmark & \cmark & \xmark & 32.0\,/\,23.5 & 4.20 & 3,671 & {\scriptsize\relcell{(+30.4\%)}} & 113.8 & 53.92 \\
\oursrow \oursname{} (A5) & \cmark & \cmark & \cmark & \cmark & \cmark & 26.2\,/\,13.4 & \textbf{2.92} & \textbf{3,778} & {\scriptsize\relcell{(+34.2\%)}} & \textbf{60.1} & 54.11 \\
\bottomrule
\end{tabularx}
\tabnote{Reuse = learner prefix-revisit observations (M). A3--A5 all use $M=3$ spare candidate sets per token. Re-prefill = actor vLLM prefix-cache miss tokens (M) on windowed variants A2--A5 (Full OPD and A1 decode complete responses in one pass). Evaluation settings are in Appendix~\ref{app:eval-config}. Throughput deltas are vs.\ Full OPD. Bold marks best per directional column. Stage timings and per-benchmark scores appear in \cref{fig:app-ablation,tab:ablation-benchmarks}.}
\end{table}

\paragraph{Effect of $K$-way supervision.}
Restricting supervision to $K=16$ candidates (A1) reduces learner time per token by $24.2\%$ and raises throughput by $8.0\%$, shortening training from $5.36$ to $4.94$\,h. Most of the remaining time is spent decoding complete rollouts ($52.2\%$).

\paragraph{Effect of windowed rollouts.}
Windowed rollouts with random stopping (A2) cut fresh tokens by $40.2\%$ and training time by $21.1\%$, to $3.90$\,h. However, resuming rollouts across windows recomputes their prefixes, and throughput falls $18.2\%$ below Full OPD. Prefix reuse (A3) turns this recomputation into $23.9$M additional observations, providing $73.4\%$ more supervision for $8.4\%$ more training time. Throughput rises by $60.0\%$ to $3{,}683~\text{obs/GPU-s}$, $30.9\%$ above Full OPD.

\paragraph{Effect of lagged synchronization.}
With $\Delta=4$, lagged synchronization (A4) publishes weights four times less often, and sync-boundary termination (A5) ends unfinished rollouts at each publication instead of rebuilding their caches. Together, they cut actor re-prefills by $49.1\%$, from $118.0$M to $60.1$M, and training time by $31.0\%$, from $4.23$ to $2.92$\,h. Throughput reaches $3{,}778~\text{obs/GPU-s}$, the highest among all variants.

Accuracy holds at every step, with all variants above Full OPD at $53.79\%$--$54.23\%$. Appendix~\ref{app:sensitivity} reports sensitivity to $\rho$, $K$, and $\Delta$, and Appendix~\ref{app:reuse-proof} validates prefix reuse against exact full-vocabulary gradients.

\begin{finding}\label{find:axes}
\textbf{\method{}'s components work together to make split rollouts efficient, offsetting the overhead that splitting introduces.} The full design raises throughput by $34.2\%$ over Full OPD, and every variant stays above Full OPD in accuracy.
\end{finding}
\FloatBarrier

\section{Related Work}
\label{sec:related}

Prior work on efficient OPD mostly targets either the vocabulary axis or the rollout axis, whereas \method{} addresses both jointly. \Cref{tab:positioning} compares representative methods across four design properties, and we discuss them below along the vocabulary axis, the rollout axis, and asynchronous training.

\begin{table}[!ht]
\centering
\caption{\textbf{Comparison of efficient on-policy distillation methods.} Symbols indicate supported (\fullcirc), partially supported (\halfcirc), or absent (\emptycirc). \method{} jointly avoids dense $|\V|$-way teacher/learner output-head projections and full-rollout completion requirements while combining continuous windowed rollouts with prefix reuse.}
\label{tab:positioning}
\leantable[\footnotesize]
\setlength{\tabcolsep}{3.5pt}
\newcommand{\pc}[1]{{\scriptsize\citep{#1}}}
\newcommand{\axisrow}[1]{\multicolumn{5}{@{\hspace{3pt}}l}{\textit{\textcolor{inkmute}{#1}}}\\}
\renewcommand{\arraystretch}{1.22}
\begin{tabularx}{\textwidth}{@{\hspace{3pt}}L*{4}{>{\centering\arraybackslash}b{1.62cm}}@{\hspace{3pt}}}
\toprule
\textbf{Method} & \textbf{Sparse heads} & \textbf{No full rollouts} & \textbf{Continuous rollouts} & \textbf{Prefix reuse} \tabhs\\
\softmidrule
Full OPD~\pc{agarwal2024gkd} & \emptycirc & \emptycirc & \emptycirc & \emptycirc \\
\axisrow{Vocabulary axis}
Top-$k$ / Tail-Agg.~\pc{li2026rethinking,huang2026taopd} & \halfcirc{} / \emptycirc & \emptycirc & \emptycirc & \emptycirc \\
DWE~\pc{dwe1} & \halfcirc & \emptycirc & \emptycirc & \emptycirc \\
\axisrow{Rollout \& async axis}
STOPD~\pc{zhang2026stopd} & \emptycirc & \fullcirc & \emptycirc & \emptycirc \\
Flash-OPD~\pc{chen2026flashopd} & \halfcirc & \fullcirc & \emptycirc & \emptycirc \\
AsyncOPD / f-OPD~\pc{kang2026asyncopd,chen2026fopd} & \emptycirc & \emptycirc & \fullcirc & \emptycirc \\
\softmidrule
\oursrow \oursname{} (ours) & \fullcirc & \fullcirc & \fullcirc & \fullcirc \\
\bottomrule
\end{tabularx}
\tabnote{Sparse heads (teacher scoring and learner training; actor decoding still samples over $|\V|$): \emptycirc{} computes dense $|\V|$-way forward normalization and backward differentiation; \halfcirc{} sparsifies backward projections while computing dense $|\V|$-way forward logits (local top-$k$ and Flash-OPD's top-16 differentiate over $k$ logits, and DWE uses sparse-backward gradients; tail-aggregation normalizes over $|\V|$); \fullcirc{} projects only $K$ candidate rows in both forward and backward passes. Continuous rollouts refills rollout slots and seals training batches continuously instead of waiting for a fixed prompt cohort to finish (across asynchronous workers in AsyncOPD/f-OPD, and across $\Delta$-step window cycles in \method{}).}
\end{table}

\paragraph{Vocabulary-efficient distillation.}
Standard OPD supervises student rollouts with full-vocabulary divergences~\citep{agarwal2024gkd,gu2024minillm}. Prior work reduces output-head cost along two directions. The first is top-$k$ OPD~\citep{li2026rethinking,huang2026taopd}, which restricts supervision to high-probability tokens. Plain top-$k$ omits tail constraints, so tail-aggregation and sample-corrected variants~\citep{huang2026taopd,yang2026resopd} recover the tail through extra normalization or correction terms. \citet{fu2026revisiting} also explore local reverse KL over the student's top-$K$ tokens augmented with the sampled token. The second is sampling, which approximates the divergence over sampled tokens or subsets~\citep{gerstenberger2020domain,lu2025opd,anshumann2025sparse}. Sparse-backward distillation~\citep{dwe1} also uses sampling to form unbiased sparse output-head gradients, yet still requires dense forward passes to compute full-vocabulary probabilities. Beyond matching next-token distributions, BiLD and CSD~\citep{li2025bild,kim2026csd} align logit differences, and OPRD~\citep{yang2026oprd} aligns intermediate hidden states to bypass output projections. In contrast, \method{} applies $K$-way restricted reverse KL directly over actor-sampled candidates during both teacher scoring and learner training, eliminating dense forward and backward output-head projections on both models while remaining consistent with $q_t$ (\cref{prop:consistency}).

\paragraph{Rollout truncation and prefix supervision.}
Recent studies~\citep{xie2026position,liu2026prefixteach} show that OPD supervision is most informative on early prefixes and weakens along long tails. Position-reweighting and prefix-truncation methods~\citep{xie2026position,zhang2026prefix,zhang2026popd} adjust per-token weights or restrict training to early prefixes. Early-stopping methods~\citep{zhang2026stopd,yang2026pruneopd,chen2026flashopd} can terminate rollouts before completion. STOPD~\citep{zhang2026stopd} samples a random length budget and corrects the resulting truncation bias with blockwise IPW. Prune-OPD~\citep{yang2026pruneopd} and Flash-OPD~\citep{chen2026flashopd} instead rely on teacher--student compatibility: Prune-OPD attenuates token rewards and adapts length budgets for subsequent batches, whereas Flash-OPD halts decoding once cumulative low-agreement events exceed a threshold. In contrast, \method{} stops rollouts randomly at window boundaries and turns prefix recomputation into additional supervision.

\paragraph{Asynchronous OPD and RL pipelines.}
In large-scale post-training clusters, asynchronous training improves throughput by generating rollouts in parallel with weight updates, at the cost of a small policy lag. Asynchronous RL systems support this design through in-flight weight updates~\citep{piche2025pipelinerl} and staleness control~\citep{fu2025areal}. Asynchronous OPD methods handle stale rollouts by recomputing the reverse KL under the current student~\citep{kang2026asyncopd} or through staleness-aware optimization~\citep{chen2026fopd,wu2026asyncopsd}. However, existing asynchronous pipelines such as AsyncOPD~\citep{kang2026asyncopd} still wait for each rollout to finish before using it for supervision. In contrast, \method{} batches rollouts in fixed-length token windows without waiting for completion, and offsets the overhead of windowed training by turning recomputed prefixes into additional supervision. Sync-boundary termination further keeps each rollout within a single policy version. In concurrent work, Streaming OPD~\citep{zhu2026streaming} similarly decouples supervision delivery from response completion by streaming segments of unfinished rollouts.

\section{Conclusion}
\label{sec:conclusion}

In this work, we introduced Distillation Without Completion (\method{}), an on-policy distillation framework that decouples training updates from both full vocabularies and full rollouts. By returning the training loop to the local, prefix-conditioned nature of teacher supervision, \method{} improves token training efficiency without sacrificing distillation quality, providing a practical foundation for large-scale on-policy distillation.
\FloatBarrier

\section*{Impact Statement}
This paper presents work whose goal is to advance the computational efficiency of on-policy distillation for language models. By reducing the compute required to distill smaller models from stronger teachers, \method{} lowers the resource barrier for training compact reasoning models. As with any distillation method, student models inherit capabilities as well as errors or biases present in the teacher, so standard safety evaluations should be applied before deployment; we foresee no additional societal risks specific to this optimization beyond those of general language model training.

\bibliographystyle{icml2027}
\bibliography{references}

\clearpage
\appendix
\section{Proofs}
\label{app:proofs}

This appendix proves the four properties used in \cref{sec:method}, in the order in which they appear. \Cref{app:proof-consistency,app:kway-grad} concern the vocabulary axis and show that $K$-way supervision keeps the teacher distribution as its target while its output-head cost scales with $K$ instead of $|\V|$. \Cref{app:stopping-theory,app:reuse-lag-theory} concern the rollout axis and show how much random stopping saves and why $M = \Delta - 1$ spare candidate sets are enough for prefix reuse. Throughout, the teacher $\pi_{\mathrm T}$ is fixed, $\theta$ denotes the student parameters, and expectations are taken over candidate sampling or random stopping.

\subsection{Target Consistency}
\label{app:proof-consistency}

$K$-way supervision replaces the full-vocabulary KL with a loss on $K$ sampled candidates (\cref{sec:kway}). We show that this restriction leaves the target unchanged: the expected loss is zero exactly when the student matches the teacher on the full vocabulary.

\begin{proposition}[Target consistency of restricted reverse KL]
\label{prop:consistency}
Fix a prefix with student logits $\mathbf z \in \mathbb R^{|\V|}$ and teacher logits $\bm\tau \in \mathbb R^{|\V|}$. Draw candidate sets $C \subseteq \V$ ($|C| \ge 2$) from any proposal distribution, and let $\mathcal L(\mathbf z) = \mathbb E_C[\KL(p_C \,\|\, q_C)]$. If the co-occurrence graph, which links two tokens whenever they can appear together in $C$, is connected, then $\mathcal L(\mathbf z) = 0$ if and only if $\mathrm{softmax}(\mathbf z) = \mathrm{softmax}(\bm\tau)$.
\end{proposition}

\begin{proof}
The idea is that each candidate set fixes the logit differences among its own tokens, and connectivity extends these differences to the whole vocabulary. For any $C$, the restricted distributions are
\begin{equation}
  p_C(v) = \frac{e^{z_v}}{\sum_{u \in C} e^{z_u}}, \qquad
  q_C(v) = \frac{e^{\tau_v}}{\sum_{u \in C} e^{\tau_u}}, \qquad v \in C.
  \label{eq:app-restricted}
\end{equation}
By Gibbs' inequality, $\KL(p_C \,\|\, q_C) \ge 0$, with equality if and only if $p_C = q_C$. Since all probabilities on $C$ are positive, this is equivalent to
\begin{equation}
  z_i - z_j = \tau_i - \tau_j \qquad \forall\, i, j \in C.
  \label{eq:app-gap}
\end{equation}
Hence $\mathcal L(\mathbf z) \ge 0$, and $\mathcal L(\mathbf z) = 0$ if and only if \cref{eq:app-gap} holds for every $C$ with positive probability, that is, on every edge of the co-occurrence graph.

If the graph is connected, any two tokens $u, v \in \V$ are joined by a path of such edges. Summing \cref{eq:app-gap} along the path gives $z_u - z_v = \tau_u - \tau_v$. Therefore $\mathbf z = \bm\tau + \alpha\mathbf 1$ for some $\alpha \in \mathbb R$, which is equivalent to $\mathrm{softmax}(\mathbf z) = \mathrm{softmax}(\bm\tau)$. Conversely, if the two softmax distributions are equal, then \cref{eq:app-gap} holds for every $C$ and $\mathcal L(\mathbf z) = 0$.
\end{proof}

The candidate sets of \method{} satisfy this condition because the actor gives every token pair positive co-occurrence probability. Moreover, the proof uses the proposal only through connectivity, so sets drawn under earlier actor weights keep the same target. This is what allows prefix reuse to pre-sample its candidate sets during decoding (\cref{sec:reuse}).

The result also covers random stopping and prefix reuse, which change how often each prefix is supervised. Both amount to weighting the per-prefix losses by positive factors. Since each loss is nonnegative, the weighted sum is zero exactly when every per-prefix loss is zero, so the target $q_t$ at each supervised prefix stays the same without importance weights.

\subsection{Gradient and Output-Head Complexity}
\label{app:kway-grad}

With the target preserved, we next derive the gradient of the restricted loss and show that computing it requires only $K$ output-head rows per position.

\begin{proposition}[Gradient and output-head complexity]
\label{prop:kway-grad}
For position $t$ with candidate set $C_t$ of size $K$, let $\mathbf z_{C_t} = W^{\mathrm S}_{C_t}\mathbf h^{\mathrm S}_t \in \mathbb R^K$ and $\bm\tau_{C_t} = W^{\mathrm T}_{C_t}\mathbf h^{\mathrm T}_t \in \mathbb R^K$ denote the restricted logit vectors. Then $\ell_t(\mathbf z_{C_t}) = \KL(p_{C_t} \,\|\, q_{C_t})$ has:
\begin{enumerate}[leftmargin=1.6em,itemsep=2pt,topsep=3pt,parsep=0pt]
  \item exact logit gradient $\mathbf g_{C_t} = \nabla_{\mathbf z_{C_t}} \ell_t = p_{C_t} \odot \big((\log p_{C_t} - \log q_{C_t}) - \ell_t\mathbf 1\big) \in \mathbb R^K$, which vanishes identically outside $C_t$ and satisfies $\mathbf 1^\top \mathbf g_{C_t} = 0$;
  \item output-head backward products touching only the $K$ indexed rows of $W^{\mathrm S}$, reducing output-head arithmetic across $N$ supervised positions from $O(N|\V|d_{\mathrm T})$ and $O(N|\V|d_{\mathrm S})$ to $O(NKd_{\mathrm T})$ and $O(NKd_{\mathrm S})$, respectively.
\end{enumerate}
\end{proposition}

\begin{proof}
Write $\bm\delta = \log p_{C_t} - \log q_{C_t} \in \mathbb R^K$, so that $\ell_t = p_{C_t}^\top \bm\delta$. Differentiating with respect to $p_{C_t}$ (treating $q_{C_t}$ as constant) gives $\partial \ell_t / \partial p_{C_t} = \bm\delta + \mathbf 1$. By the softmax Jacobian $\partial p_{C_t} / \partial \mathbf z_{C_t} = \operatorname{diag}(p_{C_t}) - p_{C_t}p_{C_t}^\top$, the chain rule yields
\begin{equation}
  \mathbf g_{C_t}
  = \nabla_{\mathbf z_{C_t}} \ell_t
  = \bigl(\operatorname{diag}(p_{C_t}) - p_{C_t}p_{C_t}^\top\bigr)(\bm\delta + \mathbf 1)
  = p_{C_t} \odot (\bm\delta - \ell_t\mathbf 1),
  \label{eq:kway-grad}
\end{equation}
since $\bigl(\operatorname{diag}(p_{C_t}) - p_{C_t}p_{C_t}^\top\bigr)\mathbf 1 = \mathbf 0$ and $p_{C_t}^\top \bm\delta = \ell_t$. Summing coordinates gives $\mathbf 1^\top \mathbf g_{C_t} = p_{C_t}^\top \bm\delta - \ell_t (p_{C_t}^\top \mathbf 1) = 0$, and all derivatives with respect to logits outside $C_t$ vanish identically because $p_{C_t}$ depends only on $\mathbf z_{C_t}$.

Applying the chain rule to $\mathbf z_{C_t} = W^{\mathrm S}_{C_t}\mathbf h^{\mathrm S}_t$ gives the output-head backward products
\begin{equation}
  \nabla_{\mathbf h^{\mathrm S}_t}\ell_t = (W^{\mathrm S}_{C_t})^\top \mathbf g_{C_t}, \qquad
  \nabla_{W^{\mathrm S}_{C_t}}\ell_t = \mathbf g_{C_t}(\mathbf h^{\mathrm S}_t)^\top,
  \label{eq:kway-bwd}
\end{equation}
with zero gradient on all rows of $W^{\mathrm S}$ outside $C_t$. Each position therefore performs $K$ inner products of dimension $d_{\mathrm T}$ on the teacher and $K$ forward plus backward products of dimension $d_{\mathrm S}$ on the student, yielding $O(NKd_{\mathrm T})$ and $O(NKd_{\mathrm S})$ total arithmetic across $N$ positions.
\end{proof}

\subsection{Random Stopping}
\label{app:stopping-theory}

We now turn to the rollout axis. We derive the expected rollout length under random stopping (\cref{eq:window-stop}) and show that stopping reduces attention cost faster than it reduces tokens (\cref{sec:stopping}). Consider a rollout whose natural completion, by EOS or the length cap, spans $J \ge 1$ windows.

\begin{proposition}[Expected window count and attention cost]
\label{prop:stopping}
Under random stopping with probability $\rho \in (0,1)$ at each completed window boundary:
\begin{enumerate}[leftmargin=1.6em,itemsep=2pt,topsep=3pt,parsep=0pt]
  \item The realized window count $W \in \{1,\dots,J\}$ satisfies $\Pr(W \ge j \mid J) = (1 - \rho)^{j-1}$ for $1 \le j \le J$, and
  \begin{equation}
    \mathbb E[W \mid J] = \frac{1 - (1 - \rho)^J}{\rho}.
    \label{eq:app-expected-windows}
  \end{equation}
  \item If the attention cost of a window is proportional to its index, so that $W$ windows cost $W(W+1)/2$ in total, then the expected fraction of attention cost that remains is smaller than the expected fraction of tokens:
  \begin{equation}
    \frac{\mathbb E[W(W+1)/2 \mid J]}{J(J+1)/2}
    < \frac{\mathbb E[W \mid J]}{J}
    \qquad \text{for all } J \ge 2.
    \label{eq:kv-area}
  \end{equation}
\end{enumerate}
\end{proposition}

\begin{proof}
The first window is always decoded, and reaching window $j \le J$ requires surviving $j-1$ independent stopping draws, so $\Pr(W \ge j \mid J) = (1-\rho)^{j-1}$. Summing these tail probabilities over $j$ gives \cref{eq:app-expected-windows}. For the attention cost, subtracting the right side of \cref{eq:kv-area} from the left gives
\[
  \frac{\mathbb E[W(W+1) \mid J] - (J+1)\,\mathbb E[W \mid J]}{J(J+1)}
  = -\frac{\mathbb E[W(J - W) \mid J]}{J(J+1)}.
\]
Since $1 \le W \le J$, we have $W(J-W) \ge 0$. For $J \ge 2$, the event $W = 1$ has probability $\rho > 0$ and gives $W(J-W) = J-1 > 0$. The expectation on the right is therefore positive, which proves \cref{eq:kv-area}.
\end{proof}

\subsection{Candidate Sets for Prefix Reuse}
\label{app:reuse-lag-theory}

Random stopping shortens rollouts, but those that continue still span several updates, and each of these updates can supervise their prefixes again. Because every revisit needs its own candidate set, and all sets are drawn during decoding, the number of revisits must be known in advance. We show that sync-boundary termination bounds it by $\Delta - 1$.

\begin{proposition}[Candidate-pool closure]
\label{prop:pool-closure}
Under $\Delta$-lagged synchronization with sync-boundary termination:
\begin{enumerate}[leftmargin=1.6em,itemsep=2pt,topsep=3pt,parsep=0pt]
  \item Every rollout is generated by a single actor version and spans at most $\Delta$ learner updates, with a policy lag of at most $\Delta - 1$ updates.
  \item Every token is reread at most $\Delta - 1$ times, so $M = \Delta - 1$ spare candidate sets per token cover every revisit.
\end{enumerate}
\end{proposition}

\begin{proof}
The actor adopts new weights only after sealing the $\Delta$ batches of a cycle, and all active rollouts end at that point (\cref{alg:method}). Every rollout therefore starts and ends within one cycle, under a single actor version, and contributes to at most $\Delta$ batches. The learner consumes these batches in $\Delta$ sequential updates, and at most $\Delta - 1$ updates have been applied since the last publication when it processes any of them, which bounds the policy lag. Finally, a token sealed in the $i$-th batch of the cycle is supervised once as a fresh token and reread in at most the $\Delta - i$ remaining updates. Since $\Delta - i \le \Delta - 1 = M$ for every $i \ge 1$, an unused candidate set is available at every revisit.
\end{proof}

\section{Experimental Details}
\label{app:impl}

This appendix describes the setup behind the experiments in \cref{sec:exp}: how the students are trained (\cref{app:training-config}), how they are evaluated (\cref{app:eval-config}), and how \method{} is implemented (\cref{app:systems}).

\subsection{Training}
\label{app:training-config}

All runs share the model pair, hardware, and optimization settings, so differences between methods come from the methods themselves. \Cref{tab:settings} lists these shared settings together with the settings specific to each method.

\begin{table}[!ht]
\centering
\caption{\textbf{Training configuration.} Left: settings shared by all methods and domains. Right: settings specific to each method.}
\label{tab:settings}
\leantable[\footnotesize]
\setlength{\tabcolsep}{4pt}
\begin{tabularx}{\textwidth}{l>{\raggedright\arraybackslash}X@{\hspace{10pt}}ll}
\toprule
\headrow \multicolumn{2}{l@{\hspace{10pt}}}{\textbf{Shared settings}} & \multicolumn{2}{@{}l}{\textbf{\method{}}} \tabhs\\
\softcmidrule{1-2}\softcmidrule{3-4}
Student & Qwen3-1.7B & Candidates $K$ & 16 ($y_t$ and 15 alternatives) \\
Teacher & Qwen3-4B-Instruct-2507 & Window width $S$ & 512 tokens \\
Prompts per domain & 12,800 (single pass) & Stopping probability $\rho$ & 0.1 \\
Prompt cap & 1,024 tokens & Synchronization lag $\Delta$ & 4 updates \\
Hardware & $1\times$ NVIDIA H100 80GB & Maximum revisits $M$ & 3 \\
Concurrent slots $R$ & 128 & Stored candidates & 64 token IDs per token \\
Rollout sampling & $T=1.0$, $\text{top-}p=1.0$ & Candidate seed & 731 \\
\softcmidrule{3-4}
Optimizer & AdamW ($\beta_1=0.9$, $\beta_2=0.999$) & \multicolumn{2}{@{}l}{\textbf{Baselines}} \\
\softcmidrule{3-4}
Learning rate & $1\times 10^{-6}$, constant & Batch (both) & 128 prompts per update \\
Weight decay / clipping & 0.01 / 1.0 & Updates (both) & 100 \\
Projection / loss precision & BF16 / FP32 & STOPD block width & 128 tokens \\
Training seed & 42 & STOPD warmup & 10 updates \\
\bottomrule
\end{tabularx}
\end{table}

Domains differ only in the training prompts, the response cap, and the fresh-token budget of \method{} (\cref{tab:domain-config}). Science responses are much shorter than those in mathematics and code, so we reduce the budget from $5RS$ to $RS$ there to keep the number of updates comparable.

\begin{table}[!ht]
\centering
\caption{\textbf{Domain-specific training settings.} The last two columns apply to \method{}.}
\label{tab:domain-config}
\leantable[\footnotesize]
\setlength{\tabcolsep}{5pt}
\begin{tabularx}{\textwidth}{lLrrr}
\toprule
\headrow \textbf{Domain} & \textbf{Training prompts} & \textbf{Response cap} & \textbf{Fresh tokens $N_{\mathrm{fresh}}$} & \textbf{Updates} \tabhs\\
\softmidrule
Mathematics & DAPO-Math~\citep{yu2025dapo} & 7,168 & 327,680 ($5RS$) & 80 \\
Code generation & DeepCoder-Preview~\citep{agentica2025deepcoder} & 7,168 & 327,680 ($5RS$) & 75 \\
Science reasoning & OpenScienceReasoning-2~\citep{nvidia2025science} & 4,096 & 65,536 ($RS$) & 120 \\
\bottomrule
\end{tabularx}
\end{table}

\subsection{Evaluation}
\label{app:eval-config}

We evaluate each student on benchmarks from its training domain. For every question, we sample $k$ responses and report their mean accuracy, denoted $\text{avg}@k$. Within each domain, all methods use the same prompts, sampling seeds, decoding settings, and grading code, with BF16 inference in vLLM.

\paragraph{Mathematics.}
\Cref{tab:benchmarks} lists the six math benchmarks and their metrics. The main results are the final checkpoints in \cref{tab:main}. The other results use a smaller $k$ and cover the intermediate checkpoints in \cref{fig:curves}, the ablation variants A1--A4 in \cref{tab:ablation}, and the non-default settings in \cref{fig:app-sensitivity}. All math evaluations sample with $T=1.0$ and $\text{top-}p=1.0$, generating at most $32{,}768$ tokens.

\begin{table}[!ht]
\centering
\caption{\textbf{Math evaluation benchmarks and metrics.}}
\label{tab:benchmarks}
\leantable[\footnotesize]
\setlength{\tabcolsep}{6pt}
\begin{tabularx}{\textwidth}{Lrrr}
\toprule
\headrow & & \multicolumn{2}{c}{\textbf{Metric}} \tabsh\\
\softcmidrule{3-4}
\headrow \textbf{Benchmark} & \textbf{Questions} & \textbf{Main results} & \textbf{Other results} \tabhs\\
\softmidrule
AIME24~\citep{maa2024aime} & 30 & $\text{avg}@16$ & $\text{avg}@8$ \\
AIME25~\citep{maa2025aime} & 30 & $\text{avg}@16$ & $\text{avg}@8$ \\
AMC23~\citep{maa2023amc,numina2024amc} & 83 & $\text{avg}@16$ & $\text{avg}@8$ \\
MATH500~\citep{hendrycks2021math,lightman2024verify} & 500 & $\text{avg}@8$ & $\text{avg}@3$ \\
OlympiadBench~\citep{he2024olympiadbench} & 675 & $\text{avg}@8$ & $\text{avg}@3$ \\
Minerva~\citep{lewkowycz2022minerva} & 272 & $\text{avg}@8$ & $\text{avg}@3$ \\
\bottomrule
\end{tabularx}
\tabnote{AMC23 is the 83-question split commonly used for mathematical RL.}
\end{table}

\paragraph{Code and science.}
\Cref{tab:benchmarks-domains} lists the benchmarks for the two additional domains in \cref{app:cross-domain}, where every result comes from a final checkpoint. Both domains sample with $T=0.7$ and $\text{top-}p=0.95$, generating at most $16{,}384$ tokens.

\begin{table}[!ht]
\centering
\caption{\textbf{Code and science evaluation benchmarks and metrics.}}
\label{tab:benchmarks-domains}
\leantable[\footnotesize]
\setlength{\tabcolsep}{6pt}
\begin{tabularx}{\textwidth}{lLrr}
\toprule
\headrow \textbf{Domain} & \textbf{Benchmark} & \textbf{Questions} & \textbf{Metric} \tabhs\\
\softmidrule
Code generation & HumanEval+~\citep{liu2023evalplus} & 164 & $\text{avg}@16$ \\
& MBPP+~\citep{liu2023evalplus} & 378 & $\text{avg}@4$ \\
& LiveCodeBench v5~\citep{jain2024livecode} & 279 & $\text{avg}@8$ \\
\softmidrule
Science reasoning & GPQA Diamond~\citep{rein2023gpqa} & 198 & $\text{avg}@8$ \\
& SuperGPQA~\citep{team2025supergpqa} & 650 & $\text{avg}@4$ \\
& SciBench~\citep{wang2023scibench} & 692 & $\text{avg}@4$ \\
\bottomrule
\end{tabularx}
\tabnote{HumanEval+ and MBPP+ use the official EvalPlus v0.3.1 prompts, and LiveCodeBench v5 uses its official prompts and harness. SuperGPQA is a fixed subset with 50 questions sampled without replacement (seed 42) from each of its 13 disciplines.}
\end{table}

\subsection{Implementation}
\label{app:systems}

Our implementation builds on verl~\citep{sheng2024hybridflow}, with FSDP2 for training and vLLM for rollouts, colocated on one GPU. Two parts differ from a standard OPD pipeline: the teacher never forms full-vocabulary logits, and the actor samples candidates while decoding.

\paragraph{Sparse teacher projection.}
The teacher runs only its transformer backbone and passes the final-layer hidden states $\mathbf h^{\mathrm T}_t$ of supervised positions to the learner, which holds a frozen copy of $W^{\mathrm T}$. Both models then project only the $K$ selected output rows per position, which realizes the $O(NKd)$ cost of \cref{prop:kway-grad} without forming dense logits. KDFlow~\citep{zhang2026kdflow} uses a similar hidden-state transfer but recomputes full-vocabulary teacher logits.

\paragraph{Candidate sampling.}
The $K$ rows are chosen during decoding. For each generated token $y_t$, the actor draws $M+1$ candidate sets from its next-token distribution, each combining $y_t$ with $K-1$ alternatives drawn without replacement. Only the token IDs are stored, so every revisit evaluates the loss under the current student parameters.

\paragraph{Training loop.}
\Cref{alg:method} combines these two parts with windowed rollouts and lagged synchronization. Our code, including batch assembly at window boundaries and memory sharing on a single GPU, is available at \url{https://github.com/dwe-lab/DWC}.

\begin{algorithm}[!ht]
\caption{\method{} training loop}
\label{alg:method}
\begin{algorithmic}[1]
\REQUIRE window $S$, fresh budget $N_{\mathrm{fresh}}$, candidates $K$, stopping prob.\ $\rho$, revisits $M$, lag $\Delta$, flag sync-boundary stop
\STATE Initialize actor slots with prompts; set $u \gets 0$
\WHILE{active rollouts or remaining prompts exist}
  \STATE $\mathcal{Q} \gets []$ \COMMENT{sealed batches under fixed actor weights}
  \FOR{$j = 1$ to $\Delta$}
    \STATE Decode $S$-token windows across slots until $N_{\mathrm{fresh}}$ fresh positions are ready, pre-sampling $M+1$ candidate sets per token
    \STATE At each window boundary, stop w.p.\ $\rho$ and admit a new prompt
    \STATE Seal ready windows into $\mathcal{F}_j$ and append $\mathcal{F}_j$ to $\mathcal{Q}$
  \ENDFOR
  \IF{sync-boundary stop}
    \STATE Terminate remaining active rollouts
  \ENDIF
  \FOR{each sealed batch $\mathcal{F} \in \mathcal{Q}$}
    \STATE Form $\mathcal B_u = \mathcal{F} \cup \mathcal{R}_u$, assigning each reread position its next unused candidate set
    \STATE Score both models on $K$ output rows per position in $\mathcal B_u$; update $\theta$ on \cref{eq:batchloss}; $u \gets u + 1$
    \IF{$\mathcal{F}$ is the last batch in $\mathcal{Q}$}
      \STATE Publish updated weights $\theta$ to the actor
    \ENDIF
  \ENDFOR
\ENDWHILE
\end{algorithmic}
\end{algorithm}
\FloatBarrier

\section{Additional Experiments}
\label{app:additional}

This appendix supplements \cref{sec:exp} in the same order. \Cref{app:efficiency} details where \method{} saves training time. \Cref{app:ablation,app:sensitivity,app:reuse-proof} extend the ablation study with stage-level and per-benchmark results, hyperparameter sweeps, and a direct check of the $K$-way gradient. \Cref{app:cross-domain} then repeats the main comparison on code generation and science reasoning.

\subsection{Training Efficiency}
\label{app:efficiency}

\Cref{tab:efficiency} shows that \method{} trains $1.84\times$ faster than Full OPD on mathematics. Here we examine which stages account for this gain and whether it holds throughout training.

\begin{table}[!ht]
\centering
\caption{\textbf{Training time by stage on mathematics} (seconds, 12,800 prompts, single H100). Parentheses give the change relative to Full OPD.}
\label{tab:stage-runtime}
\leantable[\footnotesize]
\setlength{\tabcolsep}{4pt}
\begin{tabularx}{\textwidth}{Lr@{\,}lr@{\,}lr@{\,}lrr@{\,}l}
\toprule
\headrow \textbf{Method} & \multicolumn{2}{c}{\textbf{Actor}\dn} & \multicolumn{2}{c}{\textbf{Teacher}\dn} & \multicolumn{2}{c}{\textbf{Learner}\dn} & \textbf{Handoff}\dn & \multicolumn{2}{c}{\textbf{Total}\dn} \tabhs\\
\softmidrule
Full OPD & 8,906 & & 3,218 & & 6,966 & & 192 & 19,282 & \\
STOPD & 4,274 & \relcell{($-$52.0\%)} & \textbf{2,171} & \relcell{($-$32.5\%)} & 4,447 & \relcell{($-$36.2\%)} & 131 & 11,022 & \relcell{($-$42.8\%)} \\
\oursrow \oursname{} & \textbf{3,584} & \relcell{($-$59.8\%)} & 2,514 & \relcell{($-$21.9\%)} & \textbf{4,300} & \relcell{($-$38.3\%)} & \textbf{98} & \textbf{10,496} & \relcell{($-$45.6\%)} \\
\bottomrule
\end{tabularx}
\end{table}

\Cref{tab:stage-runtime} splits the total training time by stage. Decoding is the largest cost of Full OPD, taking $46\%$ of its training time, and it is also where \method{} saves the most. Stopping rollouts early and reusing their prefixes cut actor time by $59.8\%$. The learner is the second largest cost and drops by $38.3\%$, since \method{} supervises fewer positions and projects only $K$ rows for each. STOPD also shortens decoding, but \method{} remains faster in both of these stages.

\begin{figure}[!ht]
\centering
\includegraphics[width=\textwidth]{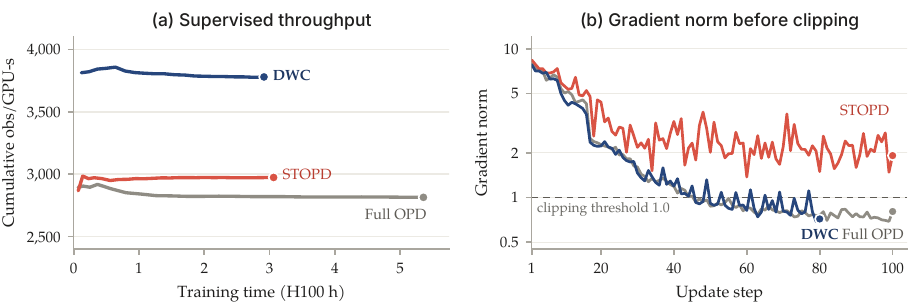}
\caption{\textbf{Throughput and gradient norm during training on mathematics.} (a) Cumulative supervised throughput over training time. (b) Global gradient norm before clipping at each update (log scale).}
\label{fig:app-efficiency}
\end{figure}

This advantage holds from the start of training to the end (\cref{fig:app-efficiency}a). Measured over every four updates, the throughput of \method{} stays between $3{,}694$ and $3{,}890~\text{obs/GPU-s}$, above the highest value of either baseline ($2{,}966$ for Full OPD and $3{,}104$ for STOPD). The higher throughput does not come at the cost of stability. As \cref{fig:app-efficiency}b shows, the gradient norm of \method{} closely follows that of Full OPD, with a median of $0.89$ versus $0.81$ after update $40$, whereas that of STOPD stays above the clipping threshold with a median of $2.14$.
\FloatBarrier

\subsection{Ablation Details}
\label{app:ablation}

\Cref{tab:ablation} reports the training time and macro-average accuracy of each variant. We break both down here, first by training stage and then by benchmark.

\begin{figure}[!ht]
\centering
\includegraphics[width=\textwidth]{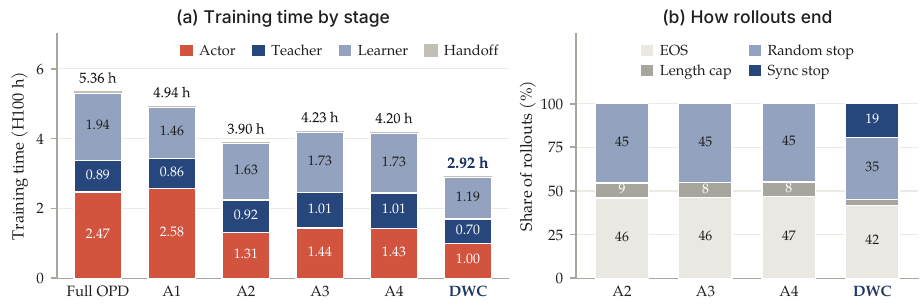}
\caption{\textbf{Runtime and rollout endings across ablation variants} (12,800 prompts, single H100). (a) Training time by stage, in hours. (b) Share of rollouts that end at EOS, at the length cap, by random stopping, or at a sync boundary, for the variants with windowed rollouts.}
\label{fig:app-ablation}
\end{figure}

\Cref{fig:app-ablation} shows that each component reduces the cost it targets. $K$-way supervision (A1) shortens the learner stage from $1.94$ to $1.46$\,h. Windowed rollouts (A2) then halve decoding, from $2.58$ to $1.31$\,h, because random stopping ends $45\%$ of rollouts early. On top of these shorter rollouts, prefix reuse (A3) adds $23.9$M observations for only $0.33$\,h of extra training time. Finally, lagged synchronization with sync-boundary termination (A4, A5) ends $19\%$ of rollouts at sync boundaries, which brings decoding down to $1.00$\,h and shortens the teacher and learner stages as well.

These savings do not cost accuracy. In \cref{tab:ablation-benchmarks}, every variant exceeds Full OPD in macro-average accuracy, as well as on AMC23 and OlympiadBench.

\begin{table}[!ht]
\centering
\caption{\textbf{Per-benchmark accuracy (\%) of each ablation variant} at the final checkpoint. Bold marks the highest score per benchmark.}
\label{tab:ablation-benchmarks}
\leantable[\footnotesize]
\setlength{\tabcolsep}{4.5pt}
\begin{tabularx}{\textwidth}{Lrrrrrrr}
\toprule
\headrow & \multicolumn{3}{c}{\footnotesize\textbf{Competition}} & \multicolumn{3}{c}{\footnotesize\textbf{General}} & \footnotesize\textbf{Overall} \tabsh\\
\arrayrulecolor{tablerule}\cmidrule(lr){2-4}\cmidrule(lr){5-7}\cmidrule(lr){8-8}\arrayrulecolor{ink}
\headrow Variant & AIME24 & AIME25 & AMC23 & MATH500 & Olympiad & Minerva & Macro-Avg\up \tabhs\\
\softmidrule
Full OPD (step-100) & 40.21 & 25.42 & 63.93 & 88.08 & 59.98 & 42.83 & 53.41 \\
A1 ($+K$-way, step-100) & \textbf{40.83} & 23.33 & 67.77 & 88.27 & 60.30 & \textbf{43.87} & 54.06 \\
A2 ($+$Window \& stop, step-99) & 37.92 & 27.92 & 66.87 & 87.93 & 60.30 & 41.79 & 53.79 \\
A3 ($+$Prefix reuse, step-99) & \textbf{40.83} & \textbf{28.33} & 65.66 & 87.80 & 60.10 & 42.65 & \textbf{54.23} \\
A4 ($+$Lagged sync, step-98) & 37.92 & 26.67 & \textbf{68.07} & 87.80 & 60.20 & 42.89 & 53.92 \\
\oursrow \textcolor{oursC}{\textbf{A5}} (\oursname{}, step-80) & 39.79 & 27.08 & 66.04 & \textbf{88.50} & \textbf{60.39} & 42.88 & 54.11 \\
\bottomrule
\end{tabularx}
\tabnote{Every variant A1--A5 exceeds Full OPD by $+0.38$ to $+0.82$ macro-average points. Evaluation settings are in \cref{app:eval-config}.}
\end{table}
\FloatBarrier

\subsection{Hyperparameter Sensitivity}
\label{app:sensitivity}

The ablation fixes the hyperparameters of \method{} at their defaults. We now vary the stopping probability $\rho$, the number of candidates $K$, and the synchronization lag $\Delta$ one at a time on mathematics, keeping $M = \Delta - 1$.

\begin{figure}[!ht]
\centering
\includegraphics[width=\textwidth]{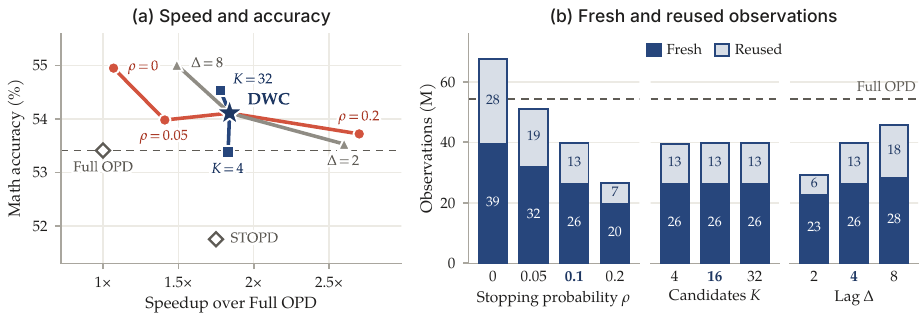}
\caption{\textbf{Sensitivity to $\rho$, $K$, and $\Delta$ on mathematics.} (a) Speedup and macro-average accuracy of each setting. Each line varies one hyperparameter through the default setting (\method{}). (b) Number of fresh and reused observations in each setting, with the default in bold. Dashed lines denote Full OPD.}
\label{fig:app-sensitivity}
\end{figure}

\Cref{fig:app-sensitivity}a shows that $\rho$ and $\Delta$ trade speed against accuracy. Raising $\rho$ from $0$ to $0.2$ increases the speedup from $1.07\times$ to $2.70\times$, while accuracy moves from $54.95\%$ to $53.72\%$. Raising $\Delta$ from $2$ to $8$ has the opposite effect: the speedup falls from $2.60\times$ to $1.49\times$, and accuracy rises from $53.53\%$ to $55.01\%$. In contrast, $K$ mainly affects accuracy, which rises from $53.38\%$ to $54.53\%$ between $K=4$ and $K=32$ while training time changes by less than $3\%$.

\Cref{fig:app-sensitivity}b explains this difference. $\rho$ and $\Delta$ control how long rollouts run: a larger $\rho$ stops them earlier, and a larger $\Delta$ lets them run longer before a sync boundary. Both therefore change how many observations are trained on. $K$ only changes how many tokens each observation compares, so the number of observations stays almost the same.

The default setting lies between these extremes, and the other settings remain effective as well. Across all of them, accuracy stays close to or above that of Full OPD ($53.41\%$) and above that of STOPD ($51.75\%$), and throughput is at least $25\%$ higher than that of Full OPD.
\FloatBarrier

\subsection{Gradient Fidelity}
\label{app:reuse-proof}

The previous results measure $K$-way supervision by its final accuracy. Here we examine its gradient directly. Each position is supervised on only $16$ of $151{,}936$ tokens, and each revisit uses a new candidate set. This raises two questions: how close one set comes to the full-vocabulary gradient, and whether further sets add information. To answer them, we compare against the exact full-vocabulary reverse-KL logit gradient on $16{,}384$ positions from $32$ student rollouts on MATH500, for the base student and for a student distilled with \method{}.

A single set is already close to the full vocabulary. Over all positions, it covers $99.17\%$--$99.37\%$ of the teacher's probability mass, and its gradient has a norm-weighted cosine similarity of $0.9996$--$0.9998$ with the exact one.

Further sets help where a single set covers the least. On high-entropy positions, where probability is spread over more tokens, four independent sets contain $51\%$--$57\%$ more unique candidates than one (\cref{tab:reuse-proof}). They reduce the missed teacher mass by $44\%$--$46\%$ and the gradient error by $28\%$--$36\%$. Repeating the same set would leave all of these values unchanged, which is why \method{} draws a new set for each revisit (\cref{sec:reuse}).

\begin{table}[!ht]
\centering
\caption{\textbf{Gradient fidelity of $m$ independent candidate sets} against the exact full-vocabulary gradient on high-entropy positions ($H > 1.0$\,nats, $K=16$; $1{,}670$ positions for the base student and $1{,}127$ for the distilled student).}
\label{tab:reuse-proof}
\leantable[\scriptsize]
\setlength{\tabcolsep}{3.5pt}
\begin{tabularx}{\textwidth}{Lrrrrrr}
\toprule
\headrow \textbf{Candidate sets ($m$)} & \textbf{Unique $|{\cup} C^{(j)}|$}\up & \textbf{Tch.\ Mass (\%)}\up & \textbf{Missed (\%)}\dn & \textbf{Top-1 (\%)}\up & \textbf{Grad Cos}\up & \textbf{MSE ($\times 10^{-3}$)}\dn \tabhs\\
\softmidrule
\multicolumn{7}{l}{\textit{Base student (Qwen3-1.7B, $H > 1.0$\,nats, mean $H = 1.46$\,nats)}} \\
$m = 1$ (fresh only) & 16.00 & 94.33 & 5.67 & 97.54 & 0.9990 & 1.793 \\
$m = 2$ & 19.99 & 95.87 & 4.13 & 98.08 & 0.9993 & 1.550 \\
$m = 3$ & 22.78 & 96.58 & 3.42 & 98.56 & 0.9994 & 1.360 \\
\oursrow $m = 4$ (full reuse, $M=3$) & \textbf{25.06} & \textbf{96.94} & \textbf{3.06} & \textbf{98.62} & \textbf{0.9995} & \textbf{1.293} \\
\softmidrule
\multicolumn{7}{l}{\textit{Distilled student (\method{} step-80, $H > 1.0$\,nats, mean $H = 1.40$\,nats)}} \\
$m = 1$ (fresh only) & 16.00 & 94.64 & 5.36 & 97.69 & 0.9994 & 0.825 \\
$m = 2$ & 19.62 & 96.19 & 3.81 & 98.58 & 0.9996 & 0.548 \\
$m = 3$ & 22.17 & 96.70 & 3.30 & 98.67 & 0.9997 & 0.528 \\
\oursrow $m = 4$ (full reuse, $M=3$) & \textbf{24.18} & \textbf{96.99} & \textbf{3.01} & \textbf{98.76} & \textbf{0.9997} & \textbf{0.528} \\
\bottomrule
\end{tabularx}
\tabnote{Grad Cos reports norm-weighted cosine similarity between the average of $m$ restricted $K$-way reverse-KL logit gradients and the exact $|\V|=151{,}936$ reverse-KL logit gradient; Grad MSE is their mean squared error per token. Repeating the same candidate set $m$ times leaves all columns unchanged ($m=1$ row).}
\end{table}
\FloatBarrier

\subsection{Code Generation and Science Reasoning}
\label{app:cross-domain}

\begin{figure}[!ht]
\centering
\includegraphics[width=\textwidth]{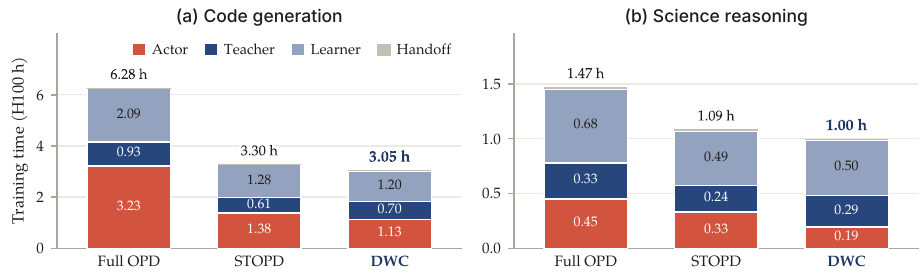}
\caption{\textbf{Training time by stage on code generation and science reasoning} (hours, 12,800 prompts per domain, single H100).}
\label{fig:app-domains}
\end{figure}

The experiments so far use mathematics. We now repeat the main comparison on code generation and science reasoning, which differ mainly in response length. Under Full OPD, responses average $4{,}787$ tokens for code and $1{,}074$ for science. Both domains use the same models and hyperparameters as mathematics, with only the fresh-token budget reduced for the shorter science responses (\cref{app:training-config}). \Cref{tab:cross-domain} reports efficiency and accuracy, and \cref{fig:app-domains} splits the training time by stage.

\begin{table}[!ht]
\centering
\caption{\textbf{Training efficiency and downstream accuracy (\%) on code generation and science reasoning} (12,800 prompts per domain, single H100). Macro averages the three benchmarks in each domain equally.}
\label{tab:cross-domain}
\leantable[\scriptsize]
\setlength{\tabcolsep}{3.5pt}
\begin{tabularx}{\textwidth}{Lr@{\,/\,}lrrr>{\hspace{4pt}}rrrr}
\toprule
\headrow & \multicolumn{5}{c}{\footnotesize\textbf{Single-H100 Training Efficiency}} & \multicolumn{4}{c}{\footnotesize\textbf{Downstream Accuracy (\%)}} \tabsh\\
\arrayrulecolor{tablerule}\cmidrule(lr){2-6}\cmidrule(l{6pt}r){7-10}\arrayrulecolor{ink}
\multicolumn{10}{l}{\textbf{(a) Code Generation} (DeepCoder-Preview, $7{,}168$-token response cap, $N_{\mathrm{fresh}}=327{,}680$)} \tabsh\\
\headrow \textbf{Method} & \multicolumn{2}{r}{\textbf{$F$\,/\,Reuse (M)}} & \textbf{obs/GPU-s}\up & \textbf{Time (h)}\dn & \textbf{Speedup}\up & \textbf{HumanEval+} & \textbf{MBPP+} & \textbf{LCBv5} & \textbf{Macro}\up \tabhs\\
\softmidrule
\tabmuted{Base (1.7B)} & \multicolumn{2}{r}{\tabmuted{--}} & \tabmuted{--} & \tabmuted{--} & \tabmuted{--} & \tabmuted{62.84} & \tabmuted{48.81} & \tabmuted{12.90} & \tabmuted{41.52} \\
\tabmuted{Teacher (4B)} & \multicolumn{2}{r}{\tabmuted{--}} & \tabmuted{--} & \tabmuted{--} & \tabmuted{--} & \tabmuted{81.97} & \tabmuted{64.29} & \tabmuted{34.14} & \tabmuted{60.13} \\
\softmidrule
Full OPD & 61.27 & 0.00 & 2,709 & 6.28 & 1.00$\times$ & 62.96 & \textbf{49.07} & 19.44 & \textbf{43.83} \\
STOPD & 33.93 & 0.00 & 2,855 & 3.30 & 1.90$\times$ & 63.26 & 48.74 & 18.41 & 43.47 \\
\oursrow \oursname{} & 24.31 & 12.97 & \textbf{3,392} & \textbf{3.05} & \textbf{2.06$\times$} & \textbf{63.41} & 48.08 & \textbf{19.85} & 43.78 \\
\softmidrule
\multicolumn{10}{l}{\textbf{(b) Science Reasoning} (OpenScienceReasoning-2, $4{,}096$-token response cap, $N_{\mathrm{fresh}}=65{,}536$)} \tabsh\\
\headrow \textbf{Method} & \multicolumn{2}{r}{\textbf{$F$\,/\,Reuse (M)}} & \textbf{obs/GPU-s}\up & \textbf{Time (h)}\dn & \textbf{Speedup}\up & \textbf{GPQA-D} & \textbf{SuperGPQA} & \textbf{SciBench} & \textbf{Macro}\up \tabhs\\
\softmidrule
\tabmuted{Base (1.7B)} & \multicolumn{2}{r}{\tabmuted{--}} & \tabmuted{--} & \tabmuted{--} & \tabmuted{--} & \tabmuted{30.87} & \tabmuted{25.35} & \tabmuted{38.55} & \tabmuted{31.59} \\
\tabmuted{Teacher (4B)} & \multicolumn{2}{r}{\tabmuted{--}} & \tabmuted{--} & \tabmuted{--} & \tabmuted{--} & \tabmuted{57.51} & \tabmuted{37.50} & \tabmuted{73.74} & \tabmuted{56.25} \\
\softmidrule
Full OPD & 13.74 & 0.00 & 2,590 & 1.47 & 1.00$\times$ & 31.50 & 25.96 & \textbf{51.59} & 36.35 \\
STOPD & 10.26 & 0.00 & 2,622 & 1.09 & 1.36$\times$ & 32.45 & 26.46 & 51.23 & 36.71 \\
\oursrow \oursname{} & 7.83 & 5.64 & \textbf{3,747} & \textbf{1.00} & \textbf{1.48$\times$} & \textbf{35.10} & \textbf{27.58} & 50.69 & \textbf{37.79} \\
\bottomrule
\end{tabularx}
\tabnote{Bold marks the best distilled student per column. Evaluation settings are in \cref{app:eval-config}.}
\end{table}

\paragraph{Code generation.}
Code responses are long, and decoding them takes more than half of Full OPD's training time. Shortening rollouts therefore pays off the most here. \method{} trains $2.06\times$ faster than Full OPD ($3.05$ vs.\ $6.28$\,h), cutting actor time by $64.8\%$ and learner time by $42.5\%$, and matches it in macro-average accuracy ($43.78\%$ vs.\ $43.83\%$). It is also faster and more accurate than STOPD ($3.30$\,h and $43.47\%$).

\paragraph{Science reasoning.}
Science responses are over four times shorter, which leaves fewer long tails to remove. Random stopping ends only $6\%$ of rollouts, compared with $32\%$ for code. \method{} still trains $1.48\times$ faster than Full OPD ($1.00$ vs.\ $1.47$\,h), because $42\%$ of its observations come from prefix reuse, which raises throughput by $44.7\%$. It also reaches the highest macro-average accuracy, $37.79\%$, which is $1.44$ points above Full OPD and $1.08$ points above STOPD.

Together with the results on mathematics, \method{} is the fastest method in all three domains, with accuracy comparable to or higher than that of Full OPD.
\FloatBarrier

\end{document}